\pdfoutput=1
\documentclass[10pt,twocolumn,letterpaper]{article}
\usepackage[T1]{fontenc}
\usepackage[pagenumbers]{cvpr}

\usepackage{amsmath,amsfonts,bm}

\def\eqref#1{equation~\ref{#1}}

\def\1{\bm{1}}

\DeclareMathAlphabet{\mathsfit}{\encodingdefault}{\sfdefault}{m}{sl}
\SetMathAlphabet{\mathsfit}{bold}{\encodingdefault}{\sfdefault}{bx}{n}

\usepackage{pifont}
\usepackage{colortbl}
\usepackage{tabularx}
\usepackage{siunitx}
\usepackage{xfp}
\newcommand{\SMTR}[1]{\num{\fpeval{100*\csname SMTR#1\endcsname}}}
\newcommand{\SMTP}[1]{\num{\fpeval{100*\csname SMTP#1\endcsname}}}
\newcommand{\SMTF}[1]{\num{\fpeval{100*\csname SMTF#1\endcsname}}}
\newcommand{\SMTT}[1]{\num{\csname SMTT#1\endcsname}}
\newcommand{\SMTO}[1]{\num{\csname SMTO#1\endcsname}}
\usepackage[most]{tcolorbox}
\tcbuselibrary{listings}
\newtcblisting{promptbox}[1]{
 enhanced,breakable,
 colback=white,colframe=black!35,
 colbacktitle=black!65,coltitle=white,
 title={#1},
 listing engine=listings,listing only,
 listing options={basicstyle=\ttfamily\scriptsize,
 breaklines=true,columns=fullflexible,
 keepspaces=true,showstringspaces=false}
}
\newcolumntype{R}{>{\raggedleft\arraybackslash}X}
\definecolor{tablegroup}{HTML}{E9ECEF}
\definecolor{tablereference}{HTML}{F3F4F5}
\definecolor{tableours}{HTML}{EAF2F8}
\newcommand{\tableformat}{\small\renewcommand{\arraystretch}{1.03}}
\newcommand{\tablegroup}[2]{\rowcolor{tablegroup}\multicolumn{#1}{l}{\textbf{#2}}\\}
\definecolor{cvprblue}{rgb}{0.21,0.49,0.74}
\usepackage[pagebackref,breaklinks,colorlinks,allcolors=cvprblue]{hyperref}

\def\confName{CVPR}
\def\confYear{2027}

\title{StreamMT-Bench: Benchmarking Multi-Turn Multimodal\\Dialogue over Long-Horizon Video Streams}
\author{%
Junhao Chen$^{1}$\quad
Bowen Wang$^{1,\dagger}$\quad
Zhiqian Yang$^{1}$\quad
Yupei Guo$^{1}$\\
Misato Naito$^{2}$\quad
Ken Miyamoto$^{2}$\quad
Shotaro Miwa$^{3}$\quad
Yuta Nakashima$^{1}$\\[0.4em]
$^{1}$The University of Osaka\quad
$^{2}$Mitsubishi Electric Corporation\quad
$^{3}$AIST\\
{\tt\small junhao@im.sanken.osaka-u.ac.jp},\quad {\tt\small wang@im.sanken.osaka-u.ac.jp}\\
{\small $^{\dagger}$Corresponding author}\quad
{\tt\small \href{https://github.com/3244we/StreamMT-Bench}{github.com/3244we/StreamMT-Bench}}
}

\newcommand{\cmark}{\ding{51}}
\newcommand{\xmark}{\ding{55}}

\begin{document}
\maketitle

\begin{abstract}
Multimodal assistants are expected to follow ongoing activities and respond to questions as visual and spoken information unfolds. However, existing benchmarks do not jointly assess multimodal grounding and conversational continuity over long video streams. We introduce \textbf{StreamMT-Bench}, a benchmark for multi-turn long-form question answering over streaming long-horizon videos. We construct timestamped dialogues through Monte Carlo tree search over a video event graph, balancing conversational quality and temporal coverage. During evaluation, models see only evidence available by each question timestamp and use their own preceding answers as history. We assess answer completeness and accuracy with atomic facts and responsiveness with request processing delay. Experiments show that StreamMT-Bench remains challenging and that performance depends on how evidence is organized over time, across modalities, and across turns. Structured streaming memory with a 4K context can match or exceed uniform sampling with a 16K context at much lower delay. Visual and spoken evidence are complementary, but their combined benefit depends on memory organization. Models gain little from their own dialogue history, whereas reference answers consistently help, suggesting that earlier errors can propagate across turns.

\end{abstract}

\begin{table}[t]
\tableformat
\setlength{\tabcolsep}{1.4pt}
\centering
\caption{Comparison with existing video benchmarks.}
\vspace{-5pt}
\label{tab:benchmark_comparison}
\sbox0{\begin{tabular}{lccccc}
\toprule
\textbf{Benchmark} & \shortstack{\textbf{Duration}\\\textbf{(min)}} &\shortstack{ \textbf{Stream}\\\textbf{-ing}} & \shortstack{\textbf{Multi-}\\\textbf{turn}} & \shortstack{\textbf{Audio/}\\\textbf{speech}} & \shortstack{\textbf{Long-}\\\textbf{form}} \\
\midrule
LongVideoBench~\citep{DBLP:conf/nips/WuLCL24} & 7.9 & \xmark & \xmark & \cmark & \xmark \\
Video-MME~\citep{DBLP:conf/cvpr/FuDLLRZWZSZCLLZ25} & 17.0 & \xmark & \xmark & \cmark & \xmark \\
LVOmniBench~\citep{DBLP:journals/corr/abs-2603-19217} & 34.5 & \xmark & \xmark & \cmark & \xmark \\
LongShOTBench~\citep{DBLP:journals/corr/abs-2512-16978} & 41.3 & \xmark & \cmark & \cmark & \cmark \\
StreamingBench~\citep{Lin_2026_ICASSP} & 4.3 & \cmark & \xmark & \cmark & \xmark \\
OVO-Bench~\citep{DBLP:conf/cvpr/NiuLMGZHDDD0ZZC25} & 6.0 & \cmark & \xmark & \xmark & \xmark \\
StreamBench~\citep{DBLP:conf/iclr/XiongYYZ0ZL25} & 4.5 & \cmark & \cmark & \xmark & \cmark \\
SVBench~\citep{DBLP:conf/iclr/YangHDXQW0DX25} & 2.4 & \cmark & \cmark & \xmark & \cmark \\
OmniPro~\citep{DBLP:journals/corr/abs-2605-18577} & 3.2 & \cmark & \xmark & \cmark & \cmark \\
OmniStarPro~\citep{DBLP:journals/corr/abs-2606-17798} & 34.7 & \cmark & \cmark & \xmark & \cmark \\
\midrule
\rowcolor{tableours}
\shortstack[l]{\textbf{StreamMT-Bench}} & 53.8 & \cmark & \cmark & \cmark & \cmark \\
\bottomrule
\end{tabular}}
\ifdim\wd0>\columnwidth
  \resizebox{\columnwidth}{!}{\usebox0}
\else
  \usebox0
\fi
\vspace{-10 pt}
\end{table}

\section{Introduction}
\label{sec:introduction}

Recent advances in multimodal large language models (MLLMs) are bringing AI assistants closer to supporting people throughout their everyday activities~\citep{DBLP:conf/cvpr/ChenLWLSGLGMS24,DBLP:conf/iclr/XiongYYZ0ZL25}. Consider a meeting assistant that follows an extended discussion, observes the slides and speakers, and responds whenever a participant needs clarification. Similar interactions arise when a wearable assistant accompanies a user through daily activities or when an interactive task assistant provides guidance during an ongoing procedure~\citep{DBLP:journals/pami/GraumanWBCCFGHJKLLMNRRR25, DBLP:conf/iccv/WangKRPCABFTFJP23}. Despite their different applications, these scenarios share a common demand: MLLMs must process visual and spoken information as it becomes available, retain and integrate relevant evidence over extended periods, and sustain coherent dialogue by providing detailed, free-form responses as users' needs emerge.

Building on these observations, we formulate this challenge as multi-turn long-form question answering~\citep{DBLP:conf/acl/FanJPGWA19, DBLP:conf/aaai/ChenWJN25} (with sentence-level free-text answers) over streaming long-horizon videos, where the model incrementally observes visual and spoken content and answers questions raised at different points during playback. Sustaining such dialogue requires models to retain relevant evidence from earlier observations, integrate visual and spoken information, and reliably use information from preceding exchanges. Figure~\ref{fig:case_example} illustrates these demands with three consecutive turns from a StreamMT-Bench dialogue.

\begin{figure*}[t]
    \centering
    \includegraphics[width=\linewidth]{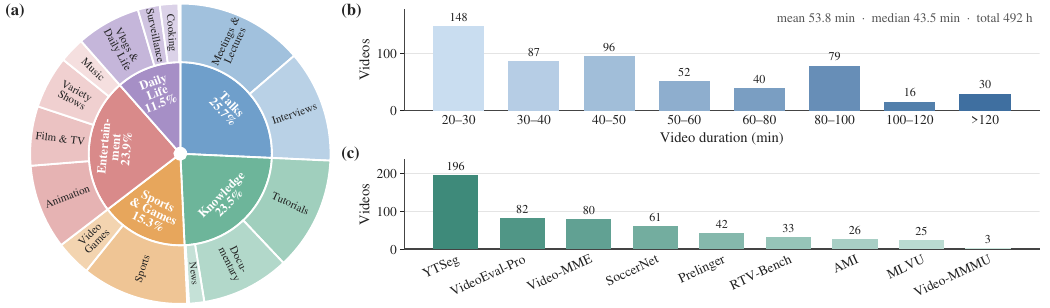}
    \vspace{-10pt}
    \caption{Video collection statistics: (a) content categories (outer ring) and domains (inner ring), (b) video durations, and (c) data sources.}
    \label{fig:dataset_statistics}
    \vspace{-10pt}
\end{figure*}

Existing benchmarks have made substantial progress toward this setting. Streaming video benchmarks assess historical recall, multi-turn interaction, or audio-aware understanding, but do not jointly evaluate these abilities in multi-turn long-form question answering~\citep{DBLP:conf/iclr/XiongYYZ0ZL25,DBLP:conf/iclr/YangHDXQW0DX25,DBLP:journals/corr/abs-2605-18577,DBLP:journals/corr/abs-2606-17798}. Offline benchmarks cover long-video multimodal reasoning and dialogue, but do not reflect streaming interactions in which questions arise while the video is still arriving~\citep{DBLP:conf/nips/WuLCL24,DBLP:conf/cvpr/FuDLLRZWZSZCLLZ25,DBLP:journals/corr/abs-2603-19217,DBLP:journals/corr/abs-2512-16978}. As summarized in Table~\ref{tab:benchmark_comparison}, existing benchmarks leave open whether an assistant can follow an ongoing activity over an extended period and provide detailed, free-form answers to successive questions grounded in what it has seen, heard, and discussed with the user.

To bridge this gap, we introduce \textbf{StreamMT-Bench}, a benchmark for multi-turn dialogue during long-video playback. Models are asked to provide detailed, free-form answers at different timestamps using the visual and spoken information available so far and the preceding dialogue. We construct 817 such dialogues containing 3,286 question-answer turns from 548 videos, totaling 491.5 hours across nine public sources and 16 content categories.

Constructing dialogues for this setting requires tracking when visual and spoken evidence becomes available and how it connects across the video. We therefore organize each video into a video event graph, with timestamped events recording its content and shared entities linking related events. We then use Monte Carlo tree search (MCTS)~\citep{kocsis2006bandit, DBLP:journals/tciaig/BrownePWLCRTPSC12} to explore paths through the graph and decide when to generate question-answer turns, selecting dialogues that balance conversational quality and temporal coverage while grounding each answer in evidence available at its question timestamp. During evaluation, we ask questions at their timestamps and provide the model with preceding questions and its own answers as dialogue history, following the dynamic evaluation protocol of KnowMT-Bench~\citep{DBLP:journals/corr/abs-2509-21856}. We compare the atomic facts in model responses with those in reference answers to assess answer completeness (recall) and accuracy (precision), and combine these metrics into F1~\citep{DBLP:journals/corr/abs-2509-21856}, while request processing delay (RPD)~\citep{DBLP:conf/iclr/XiongYYZ0ZL25} measures how quickly a model begins responding after a question arrives.

\begin{figure*}[t]
    \centering
    \includegraphics[width=\textwidth]{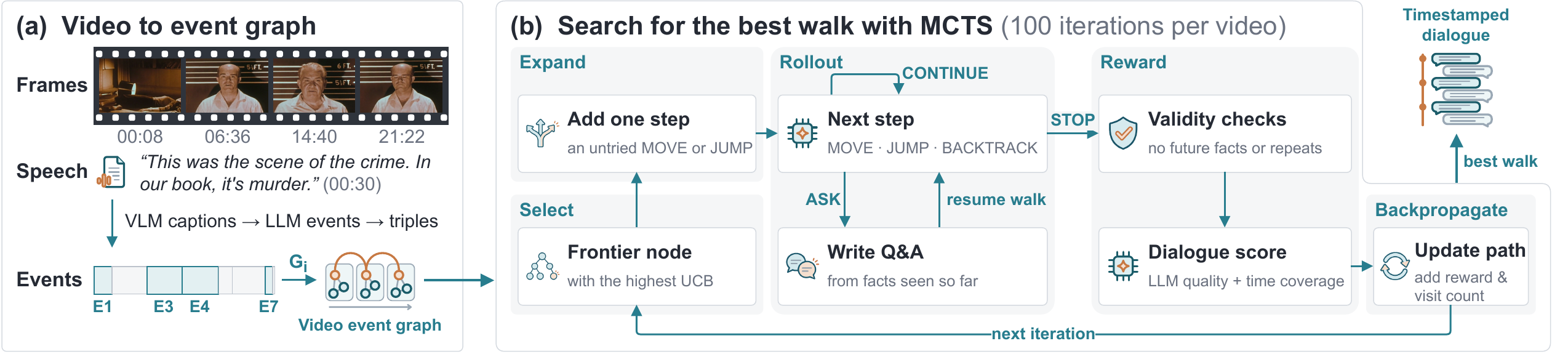}
    \caption{Overview of StreamMT-Bench construction: (a) construction of the video event graph from events and the triples extracted from them, and (b) MCTS-based dialogue search over this graph. The search outputs a timestamped dialogue (Figure~\ref{fig:case_example} shows three of its turns). Figure~\ref{fig:event_graph} shows the graph and the selected search walk in detail.}
    \label{fig:streammt_overview}
    \vspace{-10pt}
\end{figure*}

To assess how well current models handle this task, we adapt representative streaming video frameworks to incorporate speech and compare their performance on StreamMT-Bench. StreamMT-Bench remains challenging: even the best-performing configuration covers fewer than half of the facts in the ground-truth answers. Within this setting, frameworks differ in how they balance answer quality and response delay. With Qwen3.5-9B, StreamChat~\citep{DBLP:conf/iclr/XiongYYZ0ZL25} achieves higher F1 than a baseline that samples frames at regular intervals, at comparable response delay. Using only 4K tokens of video evidence per question, StreamChat also matches or exceeds this baseline's F1 with a 16K-token budget while responding much faster. Combining visual and spoken input improves StreamChat over either modality alone, but does not improve this baseline over speech alone. Using ground-truth answers from earlier turns as dialogue history consistently improves answer quality, whereas using the model's own earlier answers brings little benefit.

These results yield three insights into long-video dialogue. First, how models organize historical evidence matters alongside how much they retain. Second, visual and spoken evidence are complementary, but models do not always benefit from both. Their ability to use the two sources together matters. Third, errors in earlier model responses can reduce the benefit of dialogue history, making reliable use of prior answers a challenge for multi-turn interaction.

\section{Related Work}
\label{sec:related_work}

Streaming video benchmarks evaluate models on continuously arriving video, requiring responses to be grounded in observations available up to the current time rather than a fully observed clip. Early efforts establish this online setting through temporally localized question answering. VStream-QA associates questions with specific timestamps and evaluates models using only preceding video content, while StreamingBench places multiple questions along each video stream, including queries that require real-time visual understanding, omni-source information, and evidence accumulated from earlier parts of the stream \citep{Zhang_2025_ICCV,Lin_2026_ICASSP}. OVO-Bench further systematizes temporal awareness by distinguishing backward tracing, real-time perception, and forward active responding, explicitly evaluating whether a model should answer immediately or wait for future evidence \citep{DBLP:conf/cvpr/NiuLMGZHDDD0ZZC25}. Subsequent benchmarks increasingly emphasize interaction rather than isolated queries. StreamBench includes conversational interaction together with short- and long-term memory queries, while SVBench constructs temporally linked multi-turn QA chains whose dialogue progresses together with the underlying video \citep{DBLP:conf/iclr/XiongYYZ0ZL25,DBLP:conf/iclr/YangHDXQW0DX25}. More recently, OmniPro extends streaming evaluation to omni-modal proactive interaction, requiring models to decide when and what to say from continuous video, speech, and non-speech audio \citep{DBLP:journals/corr/abs-2605-18577}. OmniStarPro complements this direction with hour-scale streams designed to evaluate long-term recall \citep{DBLP:journals/corr/abs-2606-17798}.

Offline long-video and omni-modal benchmarks complement this line by testing long-range visual, speech, and audio reasoning, sometimes through open-ended multi-turn dialogue, but they generally provide the complete video before questions are answered~\citep{DBLP:conf/nips/WuLCL24,DBLP:conf/cvpr/FuDLLRZWZSZCLLZ25,DBLP:journals/corr/abs-2603-19217,DBLP:journals/corr/abs-2512-16978}.

As summarized in Table~\ref{tab:benchmark_comparison}, existing benchmarks provide limited evidence about whether models can sustain grounded dialogue while following a long video stream. StreamMT-Bench evaluates this ability through multi-turn long-form question answering, where responses must draw on visual and spoken information observed so far and the preceding dialogue.

\section{StreamMT-Bench}
\label{sec:method}

StreamMT-Bench evaluates multi-turn long-form question answering over long video streams. At each question timestamp, a model must answer using the visual and spoken information observed so far and the preceding dialogue~\citep{DBLP:journals/corr/abs-2509-21856}. We aim to construct dialogues in which successive questions are related and earlier exchanges can provide useful context for later answers, without requiring every question to depend strictly on a previous answer. To this end, we organize video content into a temporally grounded event graph and search for coherent dialogues that cover different parts of the video (\cref{fig:streammt_overview}). We evaluate models under streaming access using answer quality and response delay.

\subsection{Video Collection}
\label{sec:video_collection}

We collect long videos from nine public sources spanning 16 content categories, including meetings, tutorials, sports, entertainment, and daily activities. The collection covers first-person, third-person, and mixed viewpoints. We retain videos longer than 20 minutes, obtaining a set $\mathcal{V}$ of 548 videos totaling 491.5 hours, with a mean duration of 53.8 minutes. \Cref{fig:dataset_statistics} summarizes the category, duration, and source distributions; the full list is in Appendix~\ref{app:video-collection}.

\subsection{Video Event Graph Construction}
\label{sec:event_graph}

A dialogue should follow related content across a long video while keeping track of when the relevant evidence appears. We therefore construct a \emph{video event graph} that links facts within an event and recurring entities across events. The graph provides a search space for identifying related topics and building multi-turn dialogues, while its event timestamps support streaming question generation (\cref{fig:streammt_overview}).

\vspace{-12pt}\paragraph{From video to events.}
For each video $V\in\mathcal{V}$, we use automatic speech recognition (ASR) to obtain timestamped utterances and fill the intervening gaps with silent intervals. We divide the video into short, potentially overlapping windows $w_1,w_2,\ldots$, with boundaries aligned to these units so that utterances are not split. Each window combines consecutive units up to 16 seconds, except when an individual unit is longer, and is represented by sampled video frames and its transcript. A vision-language model jointly processes them into a timestamped description $d_j$~\citep{DBLP:conf/iccv/KrishnaHRFN17,DBLP:conf/cvpr/YangNSMPLSS23}. Appendix~\ref{app:segment-details} details the windowing procedure.

Because these windows follow speech boundaries rather than semantic event boundaries, a single activity or discussion may span several descriptions. We therefore use an LLM to group consecutive descriptions into coherent events. At each step, it considers descriptions not yet assigned to an event, together with summaries of preceding events, and chooses the next event boundary. Writing $\mathcal{S}_{<k}=\{s_1,\ldots,s_{k-1}\}$ for preceding event summaries and $d_{\ge j}$ for the pending descriptions, the construction of the next event is expressed as
\begin{equation}
E_k=\mathcal{F}_{\mathrm{event}}(\mathcal{S}_{<k},d_{\geq j}),
\label{eq:event_generation}
\end{equation}
Each event $E_k$ has start and end times $(\tau_{s,k},\tau_{e,k})$, a concise summary $s_k$, and a detailed description $x_k$. Repeating the procedure produces a chronological sequence $\mathcal{E}=\{E_1,\ldots,E_K\}$. Details of event merging and boundary validation are given in Appendix~\ref{app:event-merging}.

\vspace{-12pt}\paragraph{From events to a graph.}
We extract subject-relation-object triples $(e^\text{s},\rho,e^\text{o})$ from each event summary $s_k$ and resolve entity mentions across events~\citep{DBLP:conf/ijcai/BankoCSBE07}. Summaries capture the main content but may omit details needed for specific questions. We therefore identify salient \emph{key entities} $\mathcal{K}$ using their frequency, coverage across events, within-event salience, and subject role. Guided by these entities, we extract additional triples from the detailed descriptions $x_k$, retaining those involving at least one key entity. Let $\mathcal{T}_k$ be the combined set of triples for event $E_k$ (Appendix~\ref{app:entity-extraction}).

\begin{figure}[t]
    \centering
    \includegraphics[width=\columnwidth]{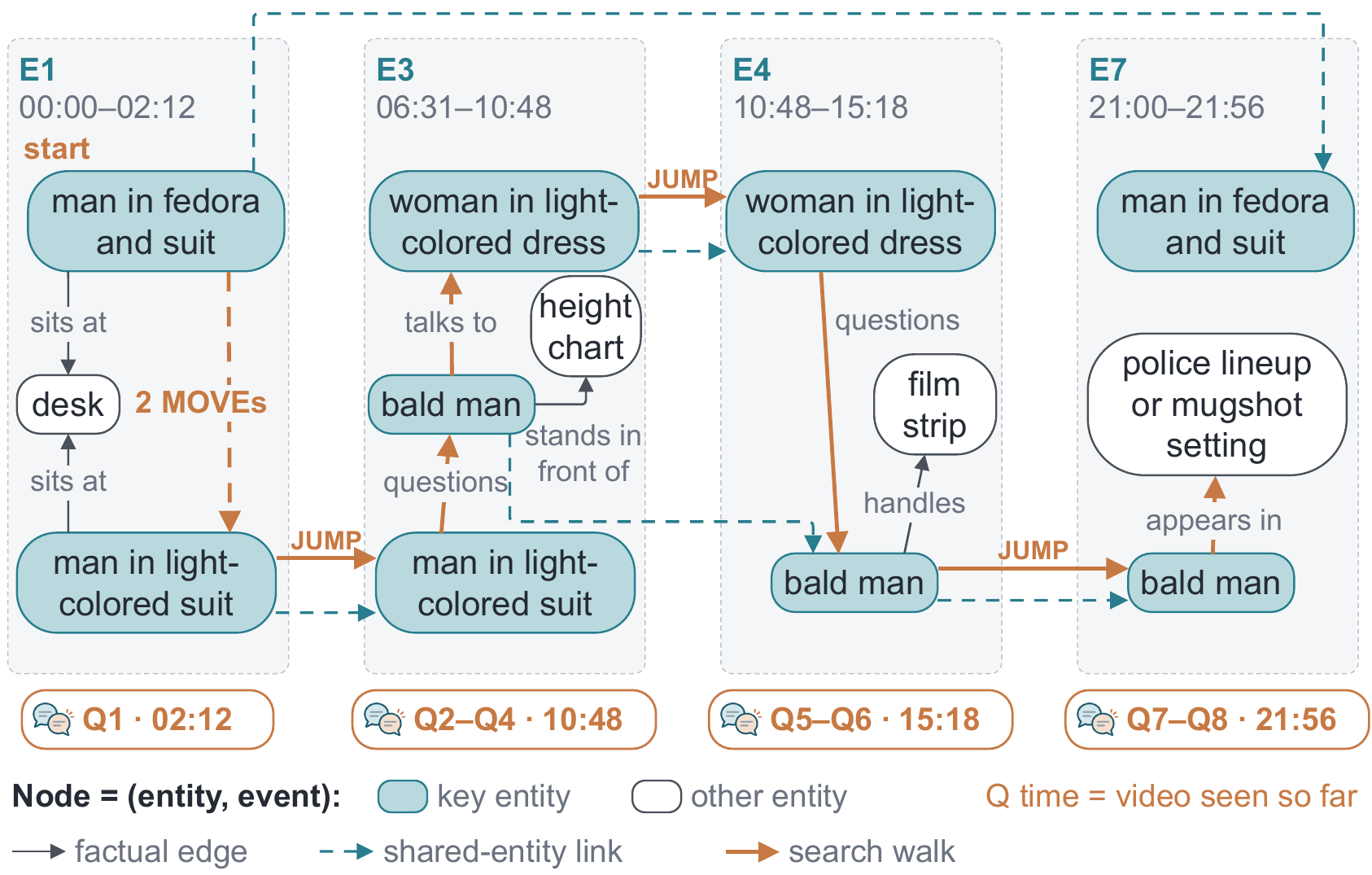}
    \vspace{-5pt}
    \caption{Excerpt of the video event graph for the example video in Figure~\ref{fig:streammt_overview}, with the walk that produced its dialogue. A MOVE follows a factual edge within an event, and a JUMP follows a shared-entity link to the same entity in another event. The dashed step abridges two MOVEs, and badges mark when questions are asked.}
    \label{fig:event_graph}
    \vspace{-10pt}
\end{figure}

The graph represents an entity separately in each event where it occurs. Specifically, a node $v=(e,k)$ denotes entity $e$ in event $E_k$ and inherits that event's time interval. Each triple in $\mathcal{T}_k$ gives a \emph{factual edge} between two nodes of the same event. To connect different events, we select a subset $\mathcal{C}\subseteq\mathcal{K}$ of important key entities and link their occurrences across events. The resulting graph is $\mathcal{G}=(\mathcal{N},\mathcal{R}\cup\mathcal{L})$, where $\mathcal{N}$ contains the entity-event nodes, $\mathcal{R}$ the factual edges, and $\mathcal{L}$ the shared-entity links. Factual edges expose details within an event, whereas shared-entity links allow the dialogue to move between related events separated in time. \Cref{fig:event_graph} illustrates both edge types in four events. Appendix~\ref{app:search-entities} specifies the entities eligible for cross-event traversal.

\subsection{Streaming Dialogue Construction}
\label{sec:dialogue_construction}

We construct dialogues by exploring the video event graph $\mathcal{G}$ and generating question-answer turns from the explored evidence. The goal is to connect related facts and topics across turns so that preceding exchanges can help interpret or answer subsequent questions.

\vspace{2mm}
\noindent\textbf{Graph-guided dialogue construction.}
We denote the current traversal path in $\mathcal{G}$ as $p=(v_1,\ldots,v_N)$, where $v_n\in\mathcal{N}$ is the node at position $n$ on the path, and $N$ is the number of nodes on the path. Along $p$, we construct a dialogue $\mathcal{Z}=(z_1,\ldots,z_T)$, where each turn $z_t=(q_t,a_t,\tau_t)$ consists of a question $q_t$, its reference answer $a_t$, and its timestamp $\tau_t$.

Dialogue construction involves two types of decisions: graph navigation and dialogue control. For navigation, \textsc{Move} follows a factual edge to another entity within the same event, while \textsc{Jump} follows a shared-entity link to the same entity in another event. \textsc{Backtrack} returns to a previous graph position to explore an alternative branch. For dialogue control, \textsc{Ask} generates a new question-answer turn, \textsc{Continue} proceeds without generating a turn, and \textsc{Stop} terminates the dialogue. Thus, graph navigation and turn generation are not one-to-one: multiple graph steps may precede a question, and multiple questions may concern the same event. \Cref{fig:event_graph} illustrates graph traversal using \textsc{Move} and \textsc{Jump}, together with the resulting question timestamps.

\begin{figure*}[t]
    \centering
    \includegraphics[width=\textwidth]{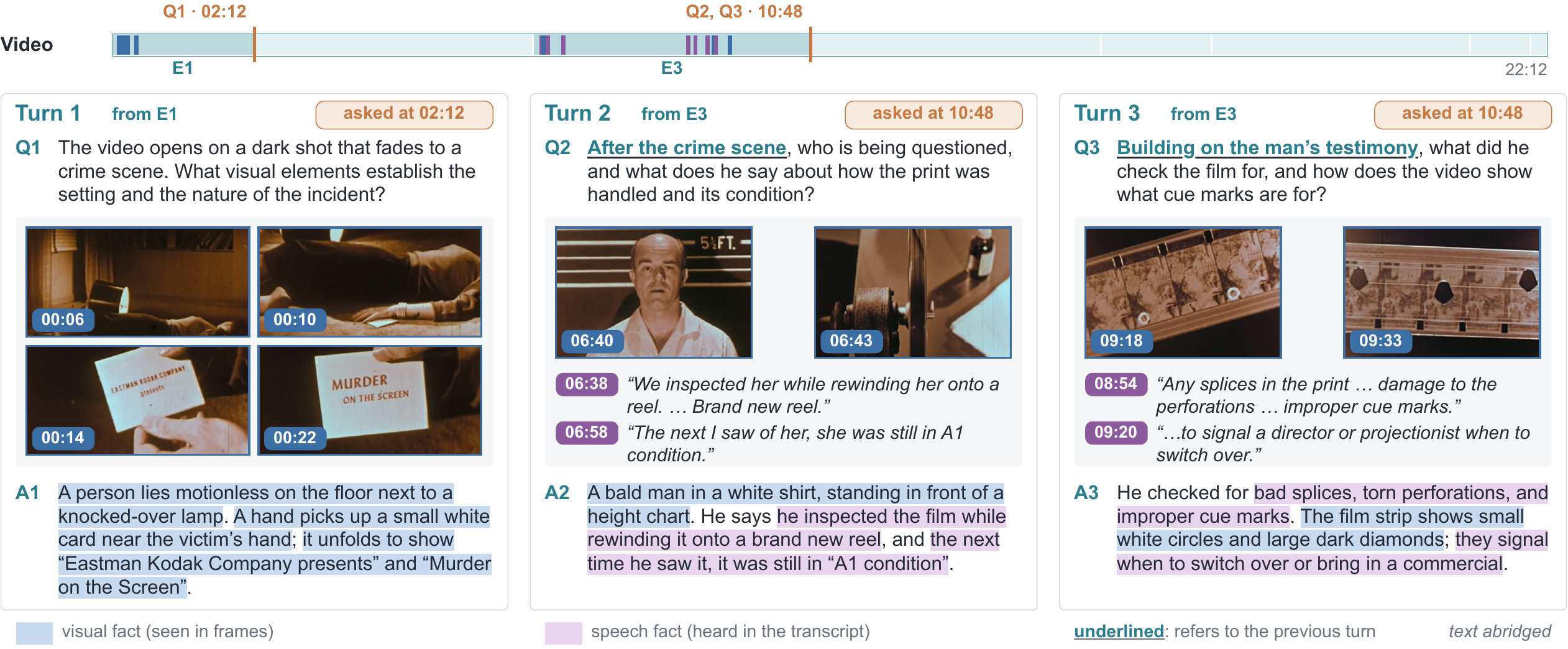}
    \vspace{-10pt}
    \caption{Three consecutive turns of a StreamMT-Bench dialogue.}
    \label{fig:case_example}
    \vspace{-10pt}
\end{figure*}

\vspace{1mm}
\noindent\textbf{Dialogue planning and generation.}
Starting from a given node, an LLM-guided procedure selects navigation and dialogue-control actions and generates question-answer turns until a dialogue is completed. Before the first question, an LLM planner prepares a dialogue plan specifying topics to discuss, connections across turns, and a target number of turns, using the overall video summary and event summaries. At each step, an LLM policy considers the current graph position, available navigation actions, explored facts, preceding dialogue, and the plan. It proposes up to five navigation candidates with scores and decides whether to \textsc{Ask}, \textsc{Continue}, or \textsc{Stop}. We select the navigation action using the policy scores and an exploration bonus.

When \textsc{Ask} is selected, an LLM generates a question and its reference answer using the current event, previously explored facts, the dialogue plan, and preceding exchanges. The plan is updated after each turn to maintain conversational continuity. The question timestamp $\tau_t$ is set to the latest end time among the events visited so far. Hence, timestamps never decrease, even when navigation returns to earlier events. The generator is instructed to use only evidence available by $\tau_t$ and the preceding dialogue; the overall video summary is used for offline planning. Details of the policy and generation procedure are given in Appendix~\ref{app:dialogue-rollout-details}.

\vspace{1mm}
\noindent\textbf{Graph traversal with MCTS.}
Combinations of graph navigation and dialogue-control decisions produce many candidate trajectories. Since dialogue quality depends on how successive questions connect, individual decisions cannot be evaluated in isolation. We therefore use MCTS~\citep{kocsis2006bandit,DBLP:journals/tciaig/BrownePWLCRTPSC12} to explore promising paths based on the overall quality and temporal coverage of the dialogues they produce.

MCTS starts from multiple entity-event nodes whose entities belong to $\mathcal{C}$, allowing different parts of the graph to be explored. Each iteration consists of \emph{selection}, \emph{expansion}, \emph{simulation}, and \emph{backpropagation}. Selection samples an unvisited frontier node, if any, or uses an upper-confidence score based on accumulated reward $Q(v)$ and visit count $c(v)$. Expansion extends the selected path through an untried \textsc{Move} or \textsc{Jump}, excluding nodes already visited along that path. Simulation, also called rollout, then applies the dialogue-generation procedure described above from the expanded node to complete a candidate dialogue. During simulation, the exploration bonus favors less-visited transitions. The reward of this dialogue is backpropagated along the selected search path to guide subsequent iterations. Search statistics are shared across paths reaching the same graph node, while their traversal and dialogue states remain separate. Details are provided in Appendices~\ref{app:dialogue-search-initialization} and~\ref{app:dialogue-search-state}.

\vspace{1mm}
\noindent\textbf{Dialogue scoring and selection.}
We evaluate each candidate dialogue using both conversational quality and temporal coverage. An LLM judge~\citep{DBLP:conf/nips/ZhengC00WZL0LXZ23,DBLP:conf/acl/BaiLBHLZLSG0O24} assesses six dimensions: relevance, coherence, interactivity, substance, naturalness, and information gain. Relevance and coherence receive greater weight to encourage connected dialogues about the video's main content. Validity checks set the quality score $J_{\mathrm{qual}}$ to zero for dialogues with repeated questions, trivial answers, fewer than three turns, or turn-associated facts from future events.
The temporal-coverage score $J_{\mathrm{time}}$ rewards dialogues whose questions cover different parts of the video rather than concentrating in a short interval. The combined reward is
\begin{equation}
J(\mathcal{Z}) =
0.7J_{\mathrm{qual}}(\mathcal{Z})
+0.3J_{\mathrm{time}}(\mathcal{Z}).
\end{equation}
We run 100 MCTS iterations per video and retain valid dialogues tied for the highest reward, allowing each video to contribute multiple dialogues. Validity checks, reward definitions, and stopping rules are detailed in Appendices~\ref{app:dialogue-reward-details} and~\ref{app:dialogue-search-budget}.
Figure~\ref{fig:case_example} shows three consecutive turns from a constructed dialogue.

\providecommand{\SMTR}[1]{\csname SMTR#1\endcsname}
\providecommand{\SMTP}[1]{\csname SMTP#1\endcsname}
\providecommand{\SMTF}[1]{\csname SMTF#1\endcsname}
\providecommand{\SMTT}[1]{\csname SMTT#1\endcsname}
\providecommand{\SMTO}[1]{\csname SMTO#1\endcsname}
\expandafter\def\csname SMTRbase_uniform_qwen35\endcsname{0.2547}
\expandafter\def\csname SMTPbase_uniform_qwen35\endcsname{0.2589}
\expandafter\def\csname SMTFbase_uniform_qwen35\endcsname{0.2375}
\expandafter\def\csname SMTTbase_uniform_qwen35\endcsname{11.078}
\expandafter\def\csname SMTObase_uniform_qwen35\endcsname{22.039}
\expandafter\def\csname SMTRbase_uniform_gemma4\endcsname{0.1921}
\expandafter\def\csname SMTPbase_uniform_gemma4\endcsname{0.3219}
\expandafter\def\csname SMTFbase_uniform_gemma4\endcsname{0.2205}
\expandafter\def\csname SMTTbase_uniform_gemma4\endcsname{9.224}
\expandafter\def\csname SMTObase_uniform_gemma4\endcsname{20.361}
\expandafter\def\csname SMTRbase_rekv_qwen35\endcsname{0.2116}
\expandafter\def\csname SMTPbase_rekv_qwen35\endcsname{0.3012}
\expandafter\def\csname SMTFbase_rekv_qwen35\endcsname{0.2295}
\expandafter\def\csname SMTTbase_rekv_qwen35\endcsname{5.811}
\expandafter\def\csname SMTObase_rekv_qwen35\endcsname{11.204}
\expandafter\def\csname SMTRbase_rekv_gemma4\endcsname{0.0929}
\expandafter\def\csname SMTPbase_rekv_gemma4\endcsname{0.2334}
\expandafter\def\csname SMTFbase_rekv_gemma4\endcsname{0.1143}
\expandafter\def\csname SMTTbase_rekv_gemma4\endcsname{2.371}
\expandafter\def\csname SMTObase_rekv_gemma4\endcsname{14.296}
\expandafter\def\csname SMTRbase_stc_qwen35\endcsname{0.2149}
\expandafter\def\csname SMTPbase_stc_qwen35\endcsname{0.3054}
\expandafter\def\csname SMTFbase_stc_qwen35\endcsname{0.2332}
\expandafter\def\csname SMTTbase_stc_qwen35\endcsname{8.819}
\expandafter\def\csname SMTObase_stc_qwen35\endcsname{14.644}
\expandafter\def\csname SMTRbase_stc_gemma4\endcsname{0.0897}
\expandafter\def\csname SMTPbase_stc_gemma4\endcsname{0.2383}
\expandafter\def\csname SMTFbase_stc_gemma4\endcsname{0.1131}
\expandafter\def\csname SMTTbase_stc_gemma4\endcsname{11.443}
\expandafter\def\csname SMTObase_stc_gemma4\endcsname{30.169}
\expandafter\def\csname SMTRbase_response_qwen35\endcsname{0.2319}
\expandafter\def\csname SMTPbase_response_qwen35\endcsname{0.4501}
\expandafter\def\csname SMTFbase_response_qwen35\endcsname{0.2830}
\expandafter\def\csname SMTTbase_response_qwen35\endcsname{13.177}
\expandafter\def\csname SMTObase_response_qwen35\endcsname{19.171}
\expandafter\def\csname SMTRbase_response_gemma4\endcsname{0.2276}
\expandafter\def\csname SMTPbase_response_gemma4\endcsname{0.3727}
\expandafter\def\csname SMTFbase_response_gemma4\endcsname{0.2614}
\expandafter\def\csname SMTTbase_response_gemma4\endcsname{27.389}
\expandafter\def\csname SMTObase_response_gemma4\endcsname{36.556}
\expandafter\def\csname SMTRbase_streamchat_qwen35\endcsname{0.4403}
\expandafter\def\csname SMTPbase_streamchat_qwen35\endcsname{0.3104}
\expandafter\def\csname SMTFbase_streamchat_qwen35\endcsname{0.3499}
\expandafter\def\csname SMTTbase_streamchat_qwen35\endcsname{11.553}
\expandafter\def\csname SMTObase_streamchat_qwen35\endcsname{29.533}
\expandafter\def\csname SMTRbase_streamchat_gemma4\endcsname{0.1813}
\expandafter\def\csname SMTPbase_streamchat_gemma4\endcsname{0.3283}
\expandafter\def\csname SMTFbase_streamchat_gemma4\endcsname{0.2137}
\expandafter\def\csname SMTTbase_streamchat_gemma4\endcsname{4.737}
\expandafter\def\csname SMTObase_streamchat_gemma4\endcsname{11.455}
\expandafter\def\csname SMTRbase_streamchat_longva\endcsname{0.2411}
\expandafter\def\csname SMTPbase_streamchat_longva\endcsname{0.4049}
\expandafter\def\csname SMTFbase_streamchat_longva\endcsname{0.2765}
\expandafter\def\csname SMTTbase_streamchat_longva\endcsname{6.715}
\expandafter\def\csname SMTObase_streamchat_longva\endcsname{16.952}
\expandafter\def\csname SMTRbase_vst_asr\endcsname{0.2454}
\expandafter\def\csname SMTPbase_vst_asr\endcsname{0.5566}
\expandafter\def\csname SMTFbase_vst_asr\endcsname{0.3213}
\expandafter\def\csname SMTTbase_vst_asr\endcsname{5.043}
\expandafter\def\csname SMTObase_vst_asr\endcsname{6.202}
\expandafter\def\csname SMTRlen_uniform_qwen35_8192\endcsname{0.3163}
\expandafter\def\csname SMTPlen_uniform_qwen35_8192\endcsname{0.3061}
\expandafter\def\csname SMTFlen_uniform_qwen35_8192\endcsname{0.2940}
\expandafter\def\csname SMTTlen_uniform_qwen35_8192\endcsname{21.700}
\expandafter\def\csname SMTOlen_uniform_qwen35_8192\endcsname{34.135}
\expandafter\def\csname SMTRlen_uniform_qwen35_16384\endcsname{0.3426}
\expandafter\def\csname SMTPlen_uniform_qwen35_16384\endcsname{0.3409}
\expandafter\def\csname SMTFlen_uniform_qwen35_16384\endcsname{0.3233}
\expandafter\def\csname SMTTlen_uniform_qwen35_16384\endcsname{29.589}
\expandafter\def\csname SMTOlen_uniform_qwen35_16384\endcsname{40.644}
\expandafter\def\csname SMTRlen_uniform_gemma4_8192\endcsname{0.1963}
\expandafter\def\csname SMTPlen_uniform_gemma4_8192\endcsname{0.3171}
\expandafter\def\csname SMTFlen_uniform_gemma4_8192\endcsname{0.2206}
\expandafter\def\csname SMTTlen_uniform_gemma4_8192\endcsname{20.303}
\expandafter\def\csname SMTOlen_uniform_gemma4_8192\endcsname{41.458}
\expandafter\def\csname SMTRlen_uniform_gemma4_16384\endcsname{0.1993}
\expandafter\def\csname SMTPlen_uniform_gemma4_16384\endcsname{0.2942}
\expandafter\def\csname SMTFlen_uniform_gemma4_16384\endcsname{0.2130}
\expandafter\def\csname SMTTlen_uniform_gemma4_16384\endcsname{61.998}
\expandafter\def\csname SMTOlen_uniform_gemma4_16384\endcsname{105.086}
\expandafter\def\csname SMTRlen_streamchat_qwen35_8192\endcsname{0.4528}
\expandafter\def\csname SMTPlen_streamchat_qwen35_8192\endcsname{0.3183}
\expandafter\def\csname SMTFlen_streamchat_qwen35_8192\endcsname{0.3606}
\expandafter\def\csname SMTTlen_streamchat_qwen35_8192\endcsname{9.007}
\expandafter\def\csname SMTOlen_streamchat_qwen35_8192\endcsname{26.304}
\expandafter\def\csname SMTRlen_streamchat_qwen35_16384\endcsname{0.4528}
\expandafter\def\csname SMTPlen_streamchat_qwen35_16384\endcsname{0.3188}
\expandafter\def\csname SMTFlen_streamchat_qwen35_16384\endcsname{0.3604}
\expandafter\def\csname SMTTlen_streamchat_qwen35_16384\endcsname{8.158}
\expandafter\def\csname SMTOlen_streamchat_qwen35_16384\endcsname{24.813}
\expandafter\def\csname SMTRlen_streamchat_gemma4_8192\endcsname{0.2139}
\expandafter\def\csname SMTPlen_streamchat_gemma4_8192\endcsname{0.3534}
\expandafter\def\csname SMTFlen_streamchat_gemma4_8192\endcsname{0.2464}
\expandafter\def\csname SMTTlen_streamchat_gemma4_8192\endcsname{7.644}
\expandafter\def\csname SMTOlen_streamchat_gemma4_8192\endcsname{16.462}
\expandafter\def\csname SMTRlen_streamchat_gemma4_16384\endcsname{0.2620}
\expandafter\def\csname SMTPlen_streamchat_gemma4_16384\endcsname{0.4058}
\expandafter\def\csname SMTFlen_streamchat_gemma4_16384\endcsname{0.2967}
\expandafter\def\csname SMTTlen_streamchat_gemma4_16384\endcsname{21.725}
\expandafter\def\csname SMTOlen_streamchat_gemma4_16384\endcsname{34.811}
\expandafter\def\csname SMTRqwen38_uniform\endcsname{0.2374}
\expandafter\def\csname SMTPqwen38_uniform\endcsname{0.3198}
\expandafter\def\csname SMTFqwen38_uniform\endcsname{0.2517}
\expandafter\def\csname SMTTqwen38_uniform\endcsname{18.873}
\expandafter\def\csname SMTOqwen38_uniform\endcsname{49.722}
\expandafter\def\csname SMTRqwen38_rekv\endcsname{0.2254}
\expandafter\def\csname SMTPqwen38_rekv\endcsname{0.3364}
\expandafter\def\csname SMTFqwen38_rekv\endcsname{0.2491}
\expandafter\def\csname SMTTqwen38_rekv\endcsname{7.110}
\expandafter\def\csname SMTOqwen38_rekv\endcsname{66.644}
\expandafter\def\csname SMTRqwen38_stc\endcsname{0.2298}
\expandafter\def\csname SMTPqwen38_stc\endcsname{0.3430}
\expandafter\def\csname SMTFqwen38_stc\endcsname{0.2549}
\expandafter\def\csname SMTTqwen38_stc\endcsname{8.397}
\expandafter\def\csname SMTOqwen38_stc\endcsname{66.026}
\expandafter\def\csname SMTRqwen38_response\endcsname{0.3084}
\expandafter\def\csname SMTPqwen38_response\endcsname{0.3399}
\expandafter\def\csname SMTFqwen38_response\endcsname{0.3040}
\expandafter\def\csname SMTTqwen38_response\endcsname{25.544}
\expandafter\def\csname SMTOqwen38_response\endcsname{46.795}
\expandafter\def\csname SMTRqwen38_streamchat\endcsname{0.3966}
\expandafter\def\csname SMTPqwen38_streamchat\endcsname{0.3471}
\expandafter\def\csname SMTFqwen38_streamchat\endcsname{0.3532}
\expandafter\def\csname SMTTqwen38_streamchat\endcsname{17.702}
\expandafter\def\csname SMTOqwen38_streamchat\endcsname{59.764}
\expandafter\def\csname SMTRmodal_uniform_asr_only\endcsname{0.2954}
\expandafter\def\csname SMTPmodal_uniform_asr_only\endcsname{0.2832}
\expandafter\def\csname SMTFmodal_uniform_asr_only\endcsname{0.2709}
\expandafter\def\csname SMTTmodal_uniform_asr_only\endcsname{3.389}
\expandafter\def\csname SMTOmodal_uniform_asr_only\endcsname{12.809}
\expandafter\def\csname SMTRmodal_uniform_visual_only\endcsname{0.2649}
\expandafter\def\csname SMTPmodal_uniform_visual_only\endcsname{0.2321}
\expandafter\def\csname SMTFmodal_uniform_visual_only\endcsname{0.2267}
\expandafter\def\csname SMTTmodal_uniform_visual_only\endcsname{10.501}
\expandafter\def\csname SMTOmodal_uniform_visual_only\endcsname{25.026}
\expandafter\def\csname SMTRmodal_uniform_text_only\endcsname{0.1501}
\expandafter\def\csname SMTPmodal_uniform_text_only\endcsname{0.1236}
\expandafter\def\csname SMTFmodal_uniform_text_only\endcsname{0.1134}
\expandafter\def\csname SMTTmodal_uniform_text_only\endcsname{3.113}
\expandafter\def\csname SMTOmodal_uniform_text_only\endcsname{25.183}
\expandafter\def\csname SMTRmodal_streamchat_visual_only\endcsname{0.2270}
\expandafter\def\csname SMTPmodal_streamchat_visual_only\endcsname{0.2205}
\expandafter\def\csname SMTFmodal_streamchat_visual_only\endcsname{0.2042}
\expandafter\def\csname SMTTmodal_streamchat_visual_only\endcsname{8.786}
\expandafter\def\csname SMTOmodal_streamchat_visual_only\endcsname{24.103}
\expandafter\def\csname SMTRmodal_streamchat_asr_only\endcsname{0.3466}
\expandafter\def\csname SMTPmodal_streamchat_asr_only\endcsname{0.2871}
\expandafter\def\csname SMTFmodal_streamchat_asr_only\endcsname{0.2964}
\expandafter\def\csname SMTTmodal_streamchat_asr_only\endcsname{4.470}
\expandafter\def\csname SMTOmodal_streamchat_asr_only\endcsname{17.837}
\expandafter\def\csname SMTRoffline_uniform_qwen35_fullvideo\endcsname{0.1675}
\expandafter\def\csname SMTPoffline_uniform_qwen35_fullvideo\endcsname{0.1807}
\expandafter\def\csname SMTFoffline_uniform_qwen35_fullvideo\endcsname{0.1515}
\expandafter\def\csname SMTToffline_uniform_qwen35_fullvideo\endcsname{10.064}
\expandafter\def\csname SMTOoffline_uniform_qwen35_fullvideo\endcsname{21.251}
\expandafter\def\csname SMTRoffline_uniform_gemma4_fullvideo\endcsname{0.1854}
\expandafter\def\csname SMTPoffline_uniform_gemma4_fullvideo\endcsname{0.3046}
\expandafter\def\csname SMTFoffline_uniform_gemma4_fullvideo\endcsname{0.2088}
\expandafter\def\csname SMTToffline_uniform_gemma4_fullvideo\endcsname{8.582}
\expandafter\def\csname SMTOoffline_uniform_gemma4_fullvideo\endcsname{21.106}
\expandafter\def\csname SMTRoffline_uniform_qwen38_fullvideo\endcsname{0.1601}
\expandafter\def\csname SMTPoffline_uniform_qwen38_fullvideo\endcsname{0.2519}
\expandafter\def\csname SMTFoffline_uniform_qwen38_fullvideo\endcsname{0.1728}
\expandafter\def\csname SMTToffline_uniform_qwen38_fullvideo\endcsname{14.012}
\expandafter\def\csname SMTOoffline_uniform_qwen38_fullvideo\endcsname{40.859}
\expandafter\def\csname SMTRuniform_qwen35_self_none\endcsname{0.2514}
\expandafter\def\csname SMTPuniform_qwen35_self_none\endcsname{0.2459}
\expandafter\def\csname SMTFuniform_qwen35_self_none\endcsname{0.2288}
\expandafter\def\csname SMTTuniform_qwen35_self_none\endcsname{8.395}
\expandafter\def\csname SMTOuniform_qwen35_self_none\endcsname{18.928}
\expandafter\def\csname SMTRuniform_qwen35_gt_selective\endcsname{0.2703}
\expandafter\def\csname SMTPuniform_qwen35_gt_selective\endcsname{0.2643}
\expandafter\def\csname SMTFuniform_qwen35_gt_selective\endcsname{0.2487}
\expandafter\def\csname SMTTuniform_qwen35_gt_selective\endcsname{10.539}
\expandafter\def\csname SMTOuniform_qwen35_gt_selective\endcsname{20.446}
\expandafter\def\csname SMTRuniform_qwen35_none_none\endcsname{0.2534}
\expandafter\def\csname SMTPuniform_qwen35_none_none\endcsname{0.2588}
\expandafter\def\csname SMTFuniform_qwen35_none_none\endcsname{0.2377}
\expandafter\def\csname SMTTuniform_qwen35_none_none\endcsname{7.829}
\expandafter\def\csname SMTOuniform_qwen35_none_none\endcsname{18.987}
\expandafter\def\csname SMTRstreamchat_qwen35_self_none\endcsname{0.4440}
\expandafter\def\csname SMTPstreamchat_qwen35_self_none\endcsname{0.3137}
\expandafter\def\csname SMTFstreamchat_qwen35_self_none\endcsname{0.3537}
\expandafter\def\csname SMTTstreamchat_qwen35_self_none\endcsname{4.311}
\expandafter\def\csname SMTOstreamchat_qwen35_self_none\endcsname{18.842}
\expandafter\def\csname SMTRstreamchat_qwen35_gt_selective\endcsname{0.4533}
\expandafter\def\csname SMTPstreamchat_qwen35_gt_selective\endcsname{0.3209}
\expandafter\def\csname SMTFstreamchat_qwen35_gt_selective\endcsname{0.3618}
\expandafter\def\csname SMTTstreamchat_qwen35_gt_selective\endcsname{6.167}
\expandafter\def\csname SMTOstreamchat_qwen35_gt_selective\endcsname{20.879}
\expandafter\def\csname SMTRstreamchat_qwen35_none_none\endcsname{0.4486}
\expandafter\def\csname SMTPstreamchat_qwen35_none_none\endcsname{0.3148}
\expandafter\def\csname SMTFstreamchat_qwen35_none_none\endcsname{0.3567}
\expandafter\def\csname SMTTstreamchat_qwen35_none_none\endcsname{4.517}
\expandafter\def\csname SMTOstreamchat_qwen35_none_none\endcsname{19.720}
\expandafter\def\csname SMTRuniform_qwen38_self_none\endcsname{0.2343}
\expandafter\def\csname SMTPuniform_qwen38_self_none\endcsname{0.2943}
\expandafter\def\csname SMTFuniform_qwen38_self_none\endcsname{0.2392}
\expandafter\def\csname SMTTuniform_qwen38_self_none\endcsname{9.537}
\expandafter\def\csname SMTOuniform_qwen38_self_none\endcsname{30.548}
\expandafter\def\csname SMTRuniform_qwen38_gt_selective\endcsname{0.2514}
\expandafter\def\csname SMTPuniform_qwen38_gt_selective\endcsname{0.3301}
\expandafter\def\csname SMTFuniform_qwen38_gt_selective\endcsname{0.2651}
\expandafter\def\csname SMTTuniform_qwen38_gt_selective\endcsname{13.019}
\expandafter\def\csname SMTOuniform_qwen38_gt_selective\endcsname{32.397}
\expandafter\def\csname SMTRuniform_qwen38_none_none\endcsname{0.2241}
\expandafter\def\csname SMTPuniform_qwen38_none_none\endcsname{0.3267}
\expandafter\def\csname SMTFuniform_qwen38_none_none\endcsname{0.2425}
\expandafter\def\csname SMTTuniform_qwen38_none_none\endcsname{9.395}
\expandafter\def\csname SMTOuniform_qwen38_none_none\endcsname{33.083}
\expandafter\def\csname SMTRstreamchat_qwen38_self_none\endcsname{0.4007}
\expandafter\def\csname SMTPstreamchat_qwen38_self_none\endcsname{0.3428}
\expandafter\def\csname SMTFstreamchat_qwen38_self_none\endcsname{0.3524}
\expandafter\def\csname SMTTstreamchat_qwen38_self_none\endcsname{7.118}
\expandafter\def\csname SMTOstreamchat_qwen38_self_none\endcsname{40.208}
\expandafter\def\csname SMTRstreamchat_qwen38_gt_selective\endcsname{0.4050}
\expandafter\def\csname SMTPstreamchat_qwen38_gt_selective\endcsname{0.3658}
\expandafter\def\csname SMTFstreamchat_qwen38_gt_selective\endcsname{0.3675}
\expandafter\def\csname SMTTstreamchat_qwen38_gt_selective\endcsname{8.808}
\expandafter\def\csname SMTOstreamchat_qwen38_gt_selective\endcsname{33.786}
\expandafter\def\csname SMTRstreamchat_qwen38_none_none\endcsname{0.4089}
\expandafter\def\csname SMTPstreamchat_qwen38_none_none\endcsname{0.3363}
\expandafter\def\csname SMTFstreamchat_qwen38_none_none\endcsname{0.3523}
\expandafter\def\csname SMTTstreamchat_qwen38_none_none\endcsname{8.253}
\expandafter\def\csname SMTOstreamchat_qwen38_none_none\endcsname{42.228}
\expandafter\def\csname SMTRnospeech_uniform_qwen35\endcsname{0.2870}
\expandafter\def\csname SMTPnospeech_uniform_qwen35\endcsname{0.2553}
\expandafter\def\csname SMTFnospeech_uniform_qwen35\endcsname{0.2514}
\expandafter\def\csname SMTTnospeech_uniform_qwen35\endcsname{8.962}
\expandafter\def\csname SMTOnospeech_uniform_qwen35\endcsname{22.814}
\expandafter\def\csname SMTRnospeech_streamchat_qwen35\endcsname{0.2596}
\expandafter\def\csname SMTPnospeech_streamchat_qwen35\endcsname{0.2541}
\expandafter\def\csname SMTFnospeech_streamchat_qwen35\endcsname{0.2385}
\expandafter\def\csname SMTTnospeech_streamchat_qwen35\endcsname{7.174}
\expandafter\def\csname SMTOnospeech_streamchat_qwen35\endcsname{21.061}

\begin{table*}[t]
\caption{Main results. Each column group fixes the backbone and input. \textbf{Bold} marks the best score within each of the first three groups. Others uses LongVA-7B for StreamChat and VST-7B for VST. Unif., STC, R-G1, and SC denote Uniform, STC-ReKV, Response-G1, and StreamChat.}
\vspace{-5pt}
\label{tab:main_results}
\centering
\tableformat\footnotesize
\setlength{\tabcolsep}{1.5pt}
\begin{tabular*}{\textwidth}{@{\extracolsep{\fill}}l*{17}{r}}
\toprule
& \multicolumn{5}{c}{\textbf{Qwen3.5-9B}} & \multicolumn{5}{c}{\textbf{Qwen3.8-27B}} & \multicolumn{5}{c}{\textbf{Gemma4-12B}} & \multicolumn{2}{c}{\textbf{Others}} \\
& \multicolumn{5}{c}{Vision + ASR} & \multicolumn{5}{c}{Vision + ASR} & \multicolumn{5}{c}{Vision + Audio} & \multicolumn{2}{c}{Vision + ASR} \\
\cmidrule(lr){2-6}\cmidrule(lr){7-11}\cmidrule(lr){12-16}\cmidrule(lr){17-18}
\textbf{Metric} & Unif. & ReKV & STC & R-G1 & SC & Unif. & ReKV & STC & R-G1 & SC & Unif. & ReKV & STC & R-G1 & SC & SC & VST \\
\midrule
Recall (\%) $\uparrow$ & \SMTR{base_uniform_qwen35} & \SMTR{base_rekv_qwen35} & \SMTR{base_stc_qwen35} & \SMTR{base_response_qwen35} & \textbf{\SMTR{base_streamchat_qwen35}} & \SMTR{qwen38_uniform} & \SMTR{qwen38_rekv} & \SMTR{qwen38_stc} & \SMTR{qwen38_response} & \textbf{\SMTR{qwen38_streamchat}} & \SMTR{base_uniform_gemma4} & \SMTR{base_rekv_gemma4} & \SMTR{base_stc_gemma4} & \textbf{\SMTR{base_response_gemma4}} & \SMTR{base_streamchat_gemma4} & \SMTR{base_streamchat_longva} & \SMTR{base_vst_asr} \\
Precision (\%) $\uparrow$ & \SMTP{base_uniform_qwen35} & \SMTP{base_rekv_qwen35} & \SMTP{base_stc_qwen35} & \textbf{\SMTP{base_response_qwen35}} & \SMTP{base_streamchat_qwen35} & \SMTP{qwen38_uniform} & \SMTP{qwen38_rekv} & \SMTP{qwen38_stc} & \SMTP{qwen38_response} & \textbf{\SMTP{qwen38_streamchat}} & \SMTP{base_uniform_gemma4} & \SMTP{base_rekv_gemma4} & \SMTP{base_stc_gemma4} & \textbf{\SMTP{base_response_gemma4}} & \SMTP{base_streamchat_gemma4} & \SMTP{base_streamchat_longva} & \SMTP{base_vst_asr} \\
F1 (\%) $\uparrow$ & \SMTF{base_uniform_qwen35} & \SMTF{base_rekv_qwen35} & \SMTF{base_stc_qwen35} & \SMTF{base_response_qwen35} & \textbf{\SMTF{base_streamchat_qwen35}} & \SMTF{qwen38_uniform} & \SMTF{qwen38_rekv} & \SMTF{qwen38_stc} & \SMTF{qwen38_response} & \textbf{\SMTF{qwen38_streamchat}} & \SMTF{base_uniform_gemma4} & \SMTF{base_rekv_gemma4} & \SMTF{base_stc_gemma4} & \textbf{\SMTF{base_response_gemma4}} & \SMTF{base_streamchat_gemma4} & \SMTF{base_streamchat_longva} & \SMTF{base_vst_asr} \\
RPD (s) $\downarrow$ & \SMTT{base_uniform_qwen35} & \textbf{\SMTT{base_rekv_qwen35}} & \SMTT{base_stc_qwen35} & \SMTT{base_response_qwen35} & \SMTT{base_streamchat_qwen35} & \SMTT{qwen38_uniform} & \textbf{\SMTT{qwen38_rekv}} & \SMTT{qwen38_stc} & \SMTT{qwen38_response} & \SMTT{qwen38_streamchat} & \SMTT{base_uniform_gemma4} & \textbf{\SMTT{base_rekv_gemma4}} & \SMTT{base_stc_gemma4} & \SMTT{base_response_gemma4} & \SMTT{base_streamchat_gemma4} & \SMTT{base_streamchat_longva} & \SMTT{base_vst_asr} \\
\bottomrule
\end{tabular*}
\vspace{-5pt}
\end{table*}

\subsection{Streaming Multi-Turn Evaluation}
\label{sec:evaluation_protocol}

\vspace{-2pt}\paragraph{Evaluation protocol.}
We replay each constructed dialogue as its video unfolds. Question $q_t$ is issued at timestamp $\tau_t$, and the model can access only the visual observations and temporally aligned speech available up to that time. Following the dynamic evaluation protocol of KnowMT-Bench~\citep{DBLP:journals/corr/abs-2509-21856}, each turn includes the preceding questions and the model's own answers, rather than reference answers. This setting tests whether models can use the context of their earlier exchanges while remaining exposed to errors in their own responses.

\vspace{-12pt}\paragraph{Answer quality and responsiveness.}
Because long-form answers can express the same facts in different words, we evaluate semantic content using atomic facts rather than lexical matching, following FActScore and KnowMT-Bench~\citep{DBLP:conf/emnlp/MinKLLYKIZH23,DBLP:journals/corr/abs-2509-21856}. Let $\mathcal{A}_t$ and $\hat{\mathcal{A}}_t$ be the atomic facts extracted from reference answer $a_t$ and model response $\hat a_t$, respectively. We use Qwen3.5-9B to decompose answers and judge entailment in both directions. Let $\mathcal{A}_{t,+}$ contain reference facts supported by the model response, and $\hat{\mathcal{A}}_{t,+}$ contain predicted facts supported by the reference answer. Recall measures how completely the model covers the reference facts, while precision measures how much of its response is supported by the reference:
\begin{equation}
R=\frac{\sum_{t=1}^{T}|\mathcal{A}_{t,+}|}{\sum_{t=1}^{T}|\mathcal{A}_t|},\qquad
P=\frac{\sum_{t=1}^{T}|\hat{\mathcal{A}}_{t,+}|}{\sum_{t=1}^{T}|\hat{\mathcal{A}}_t|}.
\end{equation}
We compute $F_1=2PR/(P+R)$ and average recall, precision, and F1 across dialogues. To measure responsiveness, we also report request processing delay (RPD) following StreamBench~\citep{DBLP:conf/iclr/XiongYYZ0ZL25}, the time from question arrival to the first generated token, excluding computation completed during playback. Appendix~\ref{app:experimental-settings} provides evaluation and timing details.

\section{Experiments}
\label{sec:experiments}

Answering questions during a video stream requires models to draw on evidence that accumulates over time, to combine what they see with what they hear, and to build on earlier turns of the dialogue. Our experiments first examine how existing streaming video frameworks cope with these demands on StreamMT-Bench, and then examine how each demand shapes their performance: we vary the context capacity and analyze video duration to study the use of accumulated evidence, ablate input modalities, and compare dialogue-history settings. Finally, we examine whether access to the complete video, rather than the video observed so far, makes the task easier.

\subsection{Experimental Setup}

We evaluate open-weight models on 817 generated dialogues (3,286 turns) covering 548 videos. Following KnowMT-Bench~\citep{DBLP:journals/corr/abs-2509-21856}, the main comparison uses self-history: each turn receives the preceding questions and the model's own answers, and a selective context manager keeps the information relevant to the current question. Video evidence uses a 4,096-token context capacity, allocated per framework as detailed in Appendix~\ref{app:context-budget-control}, and answers are capped at 2,048 tokens. We report factual recall, precision, F1, and RPD.

We evaluate five representative streaming video frameworks: ReKV~\citep{DBLP:conf/iclr/DiYZLZCLHSJ25}, \textsc{STC-ReKV}~\citep{Wang_2026_CVPR}, Response-G1~\citep{DBLP:conf/acl/MaTGHXHWWCYL26}, \textsc{StreamChat}~\citep{DBLP:conf/iclr/XiongYYZ0ZL25}, and VST~\citep{guan2026videostreamingthinking}. We also include \textsc{Uniform}, which uniformly samples the available video prefix, as a basic baseline. Since StreamMT-Bench includes speech, we adapt these approaches to incorporate speech alongside visual evidence (Appendix~\ref{app:speech-integration}).

For frameworks that support backbone replacement, we use open-source Qwen vision-language backbones, Qwen3.5-9B\footnote{\url{https://huggingface.co/Qwen/Qwen3.5-9B}} and Qwen3.8-27B\footnote{\url{https://huggingface.co/Qwen/Qwen3.8-27B}}, with timestamp-aligned speech transcripts. For the omni-modal Gemma4-12B\footnote{\url{https://huggingface.co/google/gemma-4-12B-it}}, we provide aligned video and audio directly. We also report StreamChat with its original LongVA-7B\footnote{\url{https://huggingface.co/lmms-lab/LongVA-7B-DPO}} backbone. VST relies on model-specific training, so we evaluate the VST-7B\footnote{\url{https://huggingface.co/Catalan258/VST-7B}} checkpoint with the same speech transcripts. All experiments were conducted on a server equipped with eight NVIDIA RTX A6000 GPUs. Detailed configurations and evaluation procedures are provided in Appendix~\ref{app:experimental-settings}.

\subsection{Main Results}
\label{sec:main_results}

Table~\ref{tab:main_results} summarizes the performance of existing streaming video frameworks on StreamMT-Bench.
Overall, the benchmark remains challenging: even the best-performing configuration, StreamChat with Qwen3.8-27B, achieves only 35.3\% F1, with 39.7\% recall and 34.7\% precision.
This indicates that current models struggle both to cover the facts required by the questions and to avoid unsupported or incorrect statements.

With the two Qwen backbones, the results highlight the importance of how historical evidence is organized.
StreamChat achieves the highest F1, outperforming Uniform by 11.2 and 10.2 percentage points with comparable RPD.
This suggests that its hierarchical memory is more effective than uniform sampling at retaining and retrieving relevant evidence.
Response-G1 achieves the second-highest F1 but incurs the longest RPD, while ReKV and STC-ReKV achieve roughly comparable F1 to Uniform with shorter delays.
VST also achieves competitive F1 (32.1\%) with low RPD (5.0\,s), although it uses a different backbone.
These results reveal substantial differences in the trade-off between answer quality and responsiveness across frameworks.

However, the relative performance of these frameworks depends on the backbone and input modality.
With Gemma4-12B, Response-G1 achieves the highest F1, while StreamChat slightly underperforms Uniform despite reducing RPD.
ReKV and STC-ReKV also suffer substantial performance drops relative to Uniform.
Moreover, Qwen3.5-9B with ASR transcripts outperforms Gemma4-12B with native audio across all five common frameworks, although the effects of backbone and input modality cannot be separated.
Together, these results highlight two key challenges in streaming video comprehension: efficiently retaining and retrieving historical evidence, and adapting evidence management strategies to different model architectures and input modalities.

\begin{table}[t]
\caption{Modality ablations with Qwen3.5-9B.}
\vspace{-5pt}
\label{tab:modality_ablation}
\centering
\tableformat
\setlength{\tabcolsep}{5pt}
\begin{tabularx}{\columnwidth}{lRRR}
\toprule
\textbf{Input} & \shortstack{\textbf{Recall}\textbf{(\%)} $\uparrow$} & \shortstack{\textbf{Precision}\textbf{(\%)} $\uparrow$} & \shortstack{\textbf{F1}\textbf{(\%)} $\uparrow$} \\
\midrule
\tablegroup{4}{Uniform}
Vision + ASR & \SMTR{base_uniform_qwen35} & \SMTP{base_uniform_qwen35} & \SMTF{base_uniform_qwen35} \\
ASR only & \SMTR{modal_uniform_asr_only} & \SMTP{modal_uniform_asr_only} & \SMTF{modal_uniform_asr_only} \\
Vision only & \SMTR{modal_uniform_visual_only} & \SMTP{modal_uniform_visual_only} & \SMTF{modal_uniform_visual_only} \\
Dialogue text only & \SMTR{modal_uniform_text_only} & \SMTP{modal_uniform_text_only} & \SMTF{modal_uniform_text_only} \\
\midrule
\tablegroup{4}{StreamChat}
Vision + ASR & \SMTR{base_streamchat_qwen35} & \SMTP{base_streamchat_qwen35} & \SMTF{base_streamchat_qwen35} \\
ASR only & \SMTR{modal_streamchat_asr_only} & \SMTP{modal_streamchat_asr_only} & \SMTF{modal_streamchat_asr_only} \\
Vision only & \SMTR{modal_streamchat_visual_only} & \SMTP{modal_streamchat_visual_only} & \SMTF{modal_streamchat_visual_only} \\
\bottomrule
\end{tabularx}
\vspace{0pt}
\end{table}

\begin{figure}[!t]
\centering
\includegraphics[width=\linewidth]{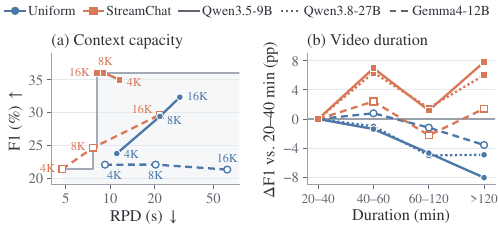}
\caption{Effect of context capacity and video duration. (a) F1 versus RPD (log scale) from 4K to 16K tokens; the grey staircase is the Pareto frontier, and the shaded region is dominated by it. (b) F1 change relative to 20--40-minute videos at 4K.}
\vspace{-5pt}
\label{fig:capacity_duration}
\end{figure}

\subsection{Effect of Context Capacity}
\label{sec:context_capacity}

We examine how the amount of video evidence available per question affects answer quality and response delay.
Specifically, we vary the context capacity from 4K to 16K tokens for Uniform, which retains uniformly sampled observations, and StreamChat, which organizes historical evidence in memory (Figure~\ref{fig:capacity_duration}a).

Increasing context capacity generally improves F1 but also increases RPD.
However, StreamChat consistently achieves a better trade-off between F1 and RPD than Uniform.
All configurations on the Pareto frontier use StreamChat, and even with only 4K tokens, StreamChat matches or exceeds Uniform's F1 at 16K tokens for both Qwen backbones, with substantially lower RPD.
These results show that effective memory organization can be more beneficial than simply increasing context capacity, enabling comparable or better answer quality with less context and lower response delay.

\subsection{Performance across Video Durations}
\label{sec:video_duration}

We examine how video duration affects answer quality under a fixed 4K-token context capacity.
Figure~\ref{fig:capacity_duration}b compares Uniform and StreamChat across video duration groups for all three backbones, with absolute scores reported in Appendix~\ref{app:video-duration}.
Uniform's F1 generally decreases as video duration increases, whereas StreamChat shows no consistent decline.
With a fixed context capacity, uniform sampling becomes sparser as videos grow longer, making it more likely to miss relevant evidence.
In contrast, StreamChat organizes historical observations in memory and retrieves information relevant to each question.
These results suggest that structured memory helps maintain answer quality over longer video streams, even with a limited context budget.

\begin{table}[t]
\caption{Dialogue-history ablations. R/P denote recall/precision; R, P, and F1 are in \%. Self and Ref. use preceding model and reference answers. None disables history or its manager.}
\vspace{-5pt}
\label{tab:dialogue_history}
\centering
\tableformat
\setlength{\tabcolsep}{2pt}
\begin{tabularx}{\columnwidth}{@{}lRRR@{\hspace{3pt}}RRR@{}}
\toprule
& \multicolumn{3}{c}{\textbf{Uniform}} & \multicolumn{3}{c}{\textbf{StreamChat}} \\
\cmidrule(lr){2-4}\cmidrule(lr){5-7}
\shortstack[l]{\textbf{History /}\textbf{Manager}} & \textbf{R} $\uparrow$ & \textbf{P} $\uparrow$ & \textbf{F1} $\uparrow$ & \textbf{R} $\uparrow$ & \textbf{P} $\uparrow$ & \textbf{F1} $\uparrow$ \\
\midrule
\tablegroup{7}{Qwen3.5-9B}
Self / Selective & \SMTR{base_uniform_qwen35} & \SMTP{base_uniform_qwen35} & \SMTF{base_uniform_qwen35} & \SMTR{base_streamchat_qwen35} & \SMTP{base_streamchat_qwen35} & \SMTF{base_streamchat_qwen35} \\
Self / None & \SMTR{uniform_qwen35_self_none} & \SMTP{uniform_qwen35_self_none} & \SMTF{uniform_qwen35_self_none} & \SMTR{streamchat_qwen35_self_none} & \SMTP{streamchat_qwen35_self_none} & \SMTF{streamchat_qwen35_self_none} \\
Ref. / Selective & \SMTR{uniform_qwen35_gt_selective} & \SMTP{uniform_qwen35_gt_selective} & \SMTF{uniform_qwen35_gt_selective} & \SMTR{streamchat_qwen35_gt_selective} & \SMTP{streamchat_qwen35_gt_selective} & \SMTF{streamchat_qwen35_gt_selective} \\
None / None & \SMTR{uniform_qwen35_none_none} & \SMTP{uniform_qwen35_none_none} & \SMTF{uniform_qwen35_none_none} & \SMTR{streamchat_qwen35_none_none} & \SMTP{streamchat_qwen35_none_none} & \SMTF{streamchat_qwen35_none_none} \\
\midrule
\tablegroup{7}{Qwen3.8-27B}
Self / Selective & \SMTR{qwen38_uniform} & \SMTP{qwen38_uniform} & \SMTF{qwen38_uniform} & \SMTR{qwen38_streamchat} & \SMTP{qwen38_streamchat} & \SMTF{qwen38_streamchat} \\
Self / None & \SMTR{uniform_qwen38_self_none} & \SMTP{uniform_qwen38_self_none} & \SMTF{uniform_qwen38_self_none} & \SMTR{streamchat_qwen38_self_none} & \SMTP{streamchat_qwen38_self_none} & \SMTF{streamchat_qwen38_self_none} \\
Ref. / Selective & \SMTR{uniform_qwen38_gt_selective} & \SMTP{uniform_qwen38_gt_selective} & \SMTF{uniform_qwen38_gt_selective} & \SMTR{streamchat_qwen38_gt_selective} & \SMTP{streamchat_qwen38_gt_selective} & \SMTF{streamchat_qwen38_gt_selective} \\
None / None & \SMTR{uniform_qwen38_none_none} & \SMTP{uniform_qwen38_none_none} & \SMTF{uniform_qwen38_none_none} & \SMTR{streamchat_qwen38_none_none} & \SMTP{streamchat_qwen38_none_none} & \SMTF{streamchat_qwen38_none_none} \\
\bottomrule
\end{tabularx}
\vspace{-10pt}
\end{table}

\subsection{Role of Multimodal Evidence}

We examine how visual and spoken evidence contribute to answer quality by ablating input modalities with Qwen3.5-9B (Table~\ref{tab:modality_ablation}).
We also evaluate Uniform using dialogue text alone to assess whether questions can be answered without video evidence~\citep{DBLP:conf/nips/ChenLDZZCDWQLZ24}.

Without video evidence, Uniform achieves only 11.3\% F1, substantially below its performance with visual or spoken input.
This indicates that StreamMT-Bench questions require information from the video rather than relying solely on model knowledge and dialogue history.
For StreamChat, combining visual and spoken evidence achieves the highest F1 (35.0\%), outperforming ASR-only (29.6\%) and vision-only (20.4\%).
In contrast, Uniform performs best with ASR-only (27.1\%), and adding visual evidence reduces F1 to 23.8\%.
These results show that visual and spoken evidence can provide complementary information, but combining them does not necessarily improve performance.
The benefit depends on how effectively a framework integrates the two modalities.
Appendix~\ref{app:modality-requirements} further examines the modality requirements of individual questions and how the frameworks use each modality.

\begin{table}[t]
\caption{Results on the visual-only split with Qwen3.5-9B.}
\vspace{-5pt}
\label{tab:speech_free}
\centering
\tableformat
\setlength{\tabcolsep}{2.8pt}
\begin{tabular*}{\columnwidth}{@{\extracolsep{\fill}}lrrrr@{}}
\toprule
\textbf{Framework} & \shortstack{\textbf{Recall}\textbf{(\%)} $\uparrow$} & \shortstack{\textbf{Precision}\textbf{(\%)} $\uparrow$} & \shortstack{\textbf{F1}\textbf{(\%)} $\uparrow$} & \shortstack{\textbf{RPD}\textbf{(s)} $\downarrow$} \\
\midrule
Uniform & \SMTR{nospeech_uniform_qwen35} & \SMTP{nospeech_uniform_qwen35} & \SMTF{nospeech_uniform_qwen35} & \SMTT{nospeech_uniform_qwen35} \\
StreamChat& \SMTR{nospeech_streamchat_qwen35} & \SMTP{nospeech_streamchat_qwen35} & \SMTF{nospeech_streamchat_qwen35} & \SMTT{nospeech_streamchat_qwen35} \\
\bottomrule
\end{tabular*}
\vspace{-10pt}
\end{table}

\begin{figure}[!t]
\centering
\includegraphics[width=0.9\linewidth]{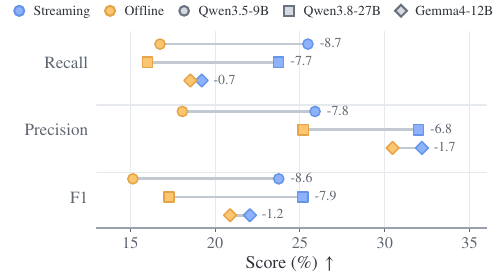}
\vspace{-5pt}
\caption{Streaming versus offline access with Uniform. Marker shape denotes the backbone and color the access setting; numbers give the offline change in percentage points.}
\label{fig:streaming_offline}
\vspace{-10pt}
\end{figure}

\subsection{Effect of Dialogue History}

We examine whether preceding dialogue helps models answer subsequent questions by comparing three settings: reference answers, model-generated answers, and no dialogue history (Table~\ref{tab:dialogue_history}).
We also evaluate the effect of selectively retaining relevant history.

Using reference answers consistently improves F1 over both model-generated and no history across the two frameworks and backbones.
This shows that accurate information from earlier turns can help answer subsequent questions.
In contrast, model-generated history provides little or inconsistent improvement over no history, suggesting that errors in previous responses may limit its usefulness, consistent with KnowMT-Bench~\citep{DBLP:journals/corr/abs-2509-21856}.
Selective history management improves F1 for Uniform but has little effect on StreamChat.
These results highlight a key challenge in multi-turn streaming video comprehension: models must not only retain previous dialogue but also reliably use its information without propagating earlier errors.

\subsection{Streaming versus Offline Access}
\label{sec:full_video_access}

We examine whether access to the complete video improves answer quality by comparing streaming and offline access with Uniform under the same input budget (Figure~\ref{fig:streaming_offline}).
Surprisingly, offline access yields lower F1 across all three backbones, with recall and precision dropping by approximately 7--9  points for both Qwen backbones.
This suggests that, under a limited input budget, sampling from the entire video may dilute relevant evidence with unrelated observations, making access to the video prefix more effective.

\subsection{Results on the Visual-Only Split}

To support models that process only visual input, StreamMT-Bench also provides a visual-only split comprising 906 dialogues from 558 videos, constructed without speech transcripts.
Table~\ref{tab:speech_free} reports results with Qwen3.5-9B.
Unlike in the main benchmark, Uniform achieves higher F1 than StreamChat, although StreamChat responds faster.
This suggests that the relative effectiveness of streaming frameworks depends on the available input modalities.

\subsection{Effect of MCTS on Dialogue Quality}

We evaluate the effectiveness of MCTS-based dialogue construction by comparing it with direct generation using the same video summaries and events, sampling one MCTS dialogue per video (Table~\ref{tab:construction_ablation}).
Although direct generation produces more turns, only 34.7\% of its dialogues pass the validity checks, compared with 100\% for MCTS.
MCTS also achieves substantially higher scores across all six quality dimensions, improving overall quality from 2.04 to 7.25.
These results suggest that graph-based search improves both the validity and quality of the constructed dialogues.

\begin{table}[t]
\caption{Dialogue-construction ablation. Quality scores use a 0--10 scale; Rel., Coh., Int., Sub., Nat., and Inf. denote relevance, coherence, interactivity, substance, naturalness, and information gain, and Overall is their weighted average.}
\vspace{-5pt}
\label{tab:construction_ablation}
\centering
\tableformat\footnotesize
\setlength{\tabcolsep}{0pt}
\begin{tabular*}{\columnwidth}{@{\extracolsep{\fill}}lrrrrrrrrr@{}}
\toprule
& \multicolumn{7}{c}{\textbf{Quality} $\uparrow$} & & \\
\cmidrule(lr){2-8}
\textbf{Method} & \textbf{Rel.} & \textbf{Coh.} & \textbf{Int.} & \textbf{Sub.} & \textbf{Nat.} & \textbf{Inf.} & \textbf{Overall} & \textbf{Valid} $\uparrow$ & \textbf{Turns} \\
\midrule
Direct & 1.52 & 2.51 & 2.59 & 2.74 & 0.82 & 2.10 & 2.04 & 34.7\% & 9.99 \\
MCTS & \textbf{4.99} & \textbf{8.18} & \textbf{9.11} & \textbf{8.46} & \textbf{4.52} & \textbf{9.55} & \textbf{7.25} & \textbf{100.0\%} & 4.11 \\
\bottomrule
\end{tabular*}
\vspace{-10pt}
\end{table}

\section{Conclusion}
\label{sec:conclusion}

We introduced StreamMT-Bench, a benchmark for multi-turn long-form question answering over long-horizon video streams, with graph-based dialogue construction and streaming evaluation.
Experiments reveal three key findings.
First, structured memory improves answer quality with less context and helps maintain performance over longer videos.
Second, visual and spoken evidence are complementary, but their effective integration depends on the framework.
Third, accurate dialogue history improves performance, whereas model-generated history provides little benefit, suggesting that earlier errors may propagate across turns.
These findings highlight key challenges in evidence management, multimodal integration, and reliable multi-turn interaction, providing directions for future streaming video assistants.

\section*{LLM Usage Statement}

Generative AI tools were used in this work to polish writing, retrieve and discover related work, assist with code implementation and figure preparation, and construct and evaluate video dialogues. Details of these procedures are provided in Sections~\ref{sec:method}--\ref{sec:experiments} and Appendices~\ref{app:experimental-settings} and~\ref{app:prompts}. The authors take responsibility for the final content of this paper.

{
\small
\bibliographystyle{ieeenat_fullname}
\bibliography{references}
}

\clearpage
\appendix
\section{Notation}
\label{app:notation}
Table~\ref{tab:notation} summarizes the notation used in Section~\ref{sec:method} and the appendices.

\begin{table*}[t]
\caption{Notation. The last column gives the section or appendix where each symbol is defined.}
\label{tab:notation}
\centering
\footnotesize
\renewcommand{\arraystretch}{1.05}
\begin{tabular}{@{}p{0.25\textwidth}p{0.55\textwidth}l@{}}
\toprule
\textbf{Symbol} & \textbf{Meaning} & \textbf{Defined in} \\
\midrule
\multicolumn{3}{@{}l}{\textit{Videos and windows}} \\
$\mathcal{V}$, $V$ & Collection of source videos; a video in $\mathcal{V}$ & \S\ref{sec:video_collection}, \S\ref{sec:event_graph} \\
$w_j$ & $j$-th window of a video, with boundaries aligned to ASR utterances and silent intervals & \S\ref{sec:event_graph}, App.~\ref{app:segment-details} \\
$d_j$ & Timestamped multimodal description of $w_j$ & \S\ref{sec:event_graph} \\
$d_{<j}$, $d_{\geq j}$ & Descriptions $d_1,\dots,d_{j-1}$; descriptions from $d_j$ onward & \S\ref{sec:event_graph} \\
\midrule
\multicolumn{3}{@{}l}{\textit{Events}} \\
$E_k$, $K$ & $k$-th event of a video; number of events & \S\ref{sec:event_graph} \\
$\mathcal{E}$ & Set of events $\{E_1,\dots,E_K\}$ & \S\ref{sec:event_graph} \\
$\tau_{\text{s},k}$, $\tau_{\text{e},k}$ & Start and end times of $E_k$ & \S\ref{sec:event_graph} \\
$s_k$, $x_k$ & Summary and detailed description of $E_k$ & \S\ref{sec:event_graph}, App.~\ref{app:event-merging} \\
$\mathcal{S}_{<k}$ & Summaries $\{s_1,\dots,s_{k-1}\}$ of the events constructed before $E_k$ & \S\ref{sec:event_graph} \\
$\mathcal{F}_{\mathrm{event}}$ & LLM-guided event-construction procedure & \S\ref{sec:event_graph}, App.~\ref{app:event-merging} \\
$\omega_k$ & Importance of $E_k$ to the main content of the video, in $[0,1]$ & \S\ref{sec:dialogue_construction}, App.~\ref{app:dialogue-rollout-details} \\
\midrule
\multicolumn{3}{@{}l}{\textit{Entities and video event graph}} \\
$e$; $(e^\text{s},\rho,e^\text{o})$ & Entity; subject--relation--object triple & \S\ref{sec:event_graph} \\
$\mathcal{T}_k$, $I_k$ & Triples extracted for $E_k$; their number & \S\ref{sec:event_graph} \\
$\mathcal{T}_{k,\mathrm{sum}}$, $\mathcal{T}_{k,\mathrm{det}}$ & Triples from $s_k$; additional key-entity triples from $x_k$ & App.~\ref{app:entity-extraction} \\
$\mathcal{T}$ & All extracted triples of a video & App.~\ref{app:entity-extraction} \\
$\phi(e)$ & Importance score of entity $e$ & App.~\ref{app:entity-extraction} \\
$\widetilde{f}_e$, $\widetilde{c}_e$, $\widetilde{\ell}_e$, $\widetilde{r}_e$ & Normalized log frequency, event coverage, mean within-event relative frequency, and subject-role ratio of $e$ & App.~\ref{app:entity-extraction} \\
$\mathcal{K}$ & Key entities, selected by $\phi(e)$ & \S\ref{sec:event_graph}, App.~\ref{app:entity-extraction} \\
$\mathcal{C}$ & Traversal entities, the higher-ranked half of $\mathcal{K}$ & App.~\ref{app:search-entities} \\
$v=(e,k)$ & Node: the occurrence of entity $e$ in event $E_k$ & \S\ref{sec:event_graph} \\
$\mathcal{N}_k$, $\mathcal{N}$ & Nodes of $E_k$; all nodes & \S\ref{sec:event_graph} \\
$\mathcal{R}_k$, $\mathcal{R}$ & Factual edges within $E_k$; all factual edges & \S\ref{sec:event_graph} \\
$\mathcal{L}$ & Shared-entity links between occurrences of the same entity of $\mathcal{C}$ in different events & \S\ref{sec:event_graph}, App.~\ref{app:entity-extraction} \\
$\mathcal{G}$ & Video event graph $(\mathcal{N},\mathcal{R}\cup\mathcal{L})$ & \S\ref{sec:event_graph} \\
\midrule
\multicolumn{3}{@{}l}{\textit{Dialogues and search}} \\
$\mathcal{Z}$, $T$ & Dialogue; number of turns & \S\ref{sec:dialogue_construction} \\
$z_t=(q_t,a_t,\tau_t)$ & $t$-th turn: question, reference answer, and question timestamp & \S\ref{sec:dialogue_construction} \\
$p=(v_1,\dots,v_N)$, $p_n$ & Path of nodes; its prefix $(v_1,\dots,v_n)$ & \S\ref{sec:dialogue_construction} \\
$v'_{n+1}$, $p'$ & Node added by expansion; path completed by simulation & \S\ref{sec:dialogue_construction} \\
$Q(v)$, $c(v)$ & Accumulated reward and visit count of node $v$ & \S\ref{sec:dialogue_construction}, App.~\ref{app:dialogue-search-initialization} \\
$\operatorname{UCB}(v)$, $\beta$, $c_{\mathrm{par}}(v)$ & Upper-confidence score; exploration weight; largest parent visit count & App.~\ref{app:dialogue-search-initialization} \\
$\sigma$ & Path-specific search state $(v,\tau_{\mathrm{seen}},p,\mathcal{U},\mathcal{H},\mathcal{F}_{\mathrm{exp}})$ & App.~\ref{app:dialogue-search-state} \\
$\tau_{\mathrm{seen}}$, $\mathcal{U}$ & Latest observed video time; visited nodes & App.~\ref{app:dialogue-search-state} \\
$\mathcal{H}$, $m$ & Partial dialogue with associated graph facts; number of completed turns & App.~\ref{app:dialogue-search-state} \\
$\mathcal{F}_t$, $\mathcal{F}_{\mathrm{exp}}$ & Graph facts associated with turn $t$; their union over completed turns & App.~\ref{app:dialogue-search-state} \\
$\operatorname{end}(f)$ & End time of the event containing fact $f$ & App.~\ref{app:dialogue-search-state} \\
$\xi^{\mathrm{pol}}$ & Context given to the rollout policy & App.~\ref{app:dialogue-rollout-details} \\
$\alpha_\ell$, $s_{\mathrm{pol}}(\alpha_\ell)$, $c(\alpha_\ell)$ & $\ell$-th candidate action; its policy score; visit count of its transition & App.~\ref{app:dialogue-rollout-details} \\
$\ell^\star$, $\alpha^\star$ & Index of the executed candidate; executed action & App.~\ref{app:dialogue-rollout-details} \\
$\mathcal{M}_{\mathrm{plan}}$, $\mathcal{M}_{\mathrm{qa}}$, $\mathcal{M}_{\mathrm{judge}}$ & Dialogue planner, question--answer generator, and dialogue judge & App.~\ref{app:dialogue-rollout-details}, \ref{app:dialogue-reward-details} \\
\midrule
\multicolumn{3}{@{}l}{\textit{Reward}} \\
$J(\mathcal{Z})$ & Reward of a dialogue, $0.7J^{\mathrm{qual}}+0.3J^{\mathrm{time}}$ & \S\ref{sec:dialogue_construction}, App.~\ref{app:dialogue-reward-details} \\
$J^{\mathrm{qual}}$, $J^{\mathrm{time}}$ & Normalized quality score (zero if a validity check fails); temporal-coverage score & App.~\ref{app:dialogue-reward-details} \\
$s^{\mathrm{main}},s^{\mathrm{coh}},s^{\mathrm{int}},s^{\mathrm{sub}},s^{\mathrm{nat}},s^{\mathrm{gain}}$; $S$ & Judge scores for relevance, coherence, interactivity, substance, naturalness, and information gain; maximum score ($S=10$) & App.~\ref{app:dialogue-reward-details} \\
$r^{\mathrm{span}}$, $r^{\mathrm{bin}}$, $r^{\mathrm{uni}}$ & Timestamp span, occupied time bins, and evenness of timestamp gaps & App.~\ref{app:dialogue-reward-details} \\
\midrule
\multicolumn{3}{@{}l}{\textit{Evaluation}} \\
$\hat{a}_t$ & Model response to $q_t$ & \S\ref{sec:evaluation_protocol} \\
$\mathcal{A}_t$, $\hat{\mathcal{A}}_t$ & Atomic facts of $a_t$; atomic facts of $\hat{a}_t$ & \S\ref{sec:evaluation_protocol} \\
$\mathcal{A}_{t,+}$, $\hat{\mathcal{A}}_{t,+}$ & Reference facts entailed by $\hat{a}_t$; predicted facts entailed by $a_t$ & \S\ref{sec:evaluation_protocol} \\
$R$, $P$, $F$ & Recall, precision, and F1 & \S\ref{sec:evaluation_protocol} \\
\bottomrule
\end{tabular}
\end{table*}

\section{Benchmark Construction Details}
\label{app:additional-details}

\subsection{Video Sources and Collection Statistics}
\label{app:video-collection}

Table~\ref{tab:video-sources} lists the nine public sources used to curate the collection. The videos cover 16 content categories, including sports, tutorials, meetings, interviews, documentaries, daily-life videos, films, and animation. The collection includes 275 third-person, 223 mixed-view, and 50 first-person videos.

\begin{table}[t]
\caption{Public sources used for video collection.}
\label{tab:video-sources}
\centering
\tableformat
\begin{tabular}{@{}p{0.78\linewidth}l@{}}
\toprule
\textbf{Source} & \textbf{Reference} \\
\midrule
Video-MME & \citep{DBLP:conf/cvpr/FuDLLRZWZSZCLLZ25} \\
MLVU & \citep{DBLP:conf/cvpr/0001S0WLXQYXZH025} \\
VideoEval-Pro & \citep{DBLP:journals/tmlr/MaRJLNZC26} \\
RTV-Bench & \citep{DBLP:conf/nips/XunTLSLZYLZWLZM25} \\
Video-MMMU & \citep{DBLP:journals/corr/abs-2501-13826} \\
YTSeg & \citep{DBLP:conf/eacl/RetkowskiW24} \\
AMI Meeting Corpus & \citep{DBLP:conf/mlmi/CarlettaABFGHKKKKLLLMPRW05} \\
SoccerNet (full-match videos) & \citep{DBLP:conf/cvpr/DeliegeCGSDNGMD21} \\
Prelinger Archives Open License Videos & \citep{prelinger_archives_open} \\
\bottomrule
\end{tabular}
\end{table}

The 548 unique videos total 491.5 hours, with a mean duration of 53.8 minutes, a median of 43.5 minutes, and a maximum of 3.7 hours. Meetings and lectures, tutorials and instruction, interviews and conversations, and sports are the four largest content groups, together accounting for 49\% of the videos. YTSeg is the largest single source. Approximately 70\% of the videos last between 20 and 60 minutes, and 30 exceed two hours. All videos last at least 20 minutes.

\subsection{Video Event Graph Construction}
\label{app:construction-details}

\subsubsection{Video Segmentation}
\label{app:segment-details}
We fill the gaps between ASR utterances with silent intervals so that these units cover the full video timeline. The first window starts with the first unit. We append complete units in temporal order until adding the next would make the span exceed 16 seconds, and end the window at the last included unit. A unit longer than 16 seconds forms a standalone window. If the first unit of the current window is longer than the 8-second stride, the next window starts right after this unit, so it overlaps the current window whenever the latter contains further units; otherwise, the next window starts at the first unit not included in the current window. We repeat this until the end of the video. Each window is represented by 32 uniformly sampled frames and its enclosed transcript, which a vision-language model jointly processes into a local multimodal description.

\subsubsection{Event Merging}
\label{app:event-merging}
We construct events chronologically in an iterative loop. Each boundary-selection call receives a timeline of confirmed event summaries followed by unassigned window descriptions in temporal order, subject to the input-context budget. The model returns an event title, an end time, and a boundary justification. The start time is fixed by the current uncovered position; the returned end time determines which consecutive window descriptions belong to the event. In Equation~\ref{eq:event_generation}, $\mathcal{F}_{\mathrm{event}}$ denotes the complete event-construction procedure, including model-based span selection, boundary validation, and summary/detail assembly. The input $d_{\geq j}$ includes only pending descriptions that fit the input budget. The predicted end time must match a window endpoint, and the first iteration uses an empty summary set $\mathcal{S}_{<1}=\emptyset$. We replace the selected windows with a confirmed event record, retain it as context, and repeat from the next unassigned window until no windows remain. The prompt asks the model to group windows sharing a narrator, scene, or narrative objective, inspect at least two windows after the starting window, and justify the boundary by comparing the last included window with the first excluded one. These continuity and boundary criteria guide the model rather than impose deterministic cut points. For each accepted event, the implementation forms the summary $s_k$ by concatenating the first sentence of each constituent window description. It constructs the detailed description $x_k$ by concatenating the full descriptions in temporal order, adding their time intervals and ordering cues. This text assembly uses no additional model call. Each event stores its start and end times, title, summary, and detailed description. Boundary validation requires the selected endpoint to coincide with a window endpoint and the constituent windows to cover the event interval without temporal gaps.

\subsubsection{Entity Selection and Targeted Extraction}
\label{app:entity-extraction}
For each event, we first extract summary triples from overlapping sentence-level chunks and from the complete summary $s_k$. The resulting set is $\mathcal{T}_{k,\mathrm{sum}}$. We disambiguate entity and relation mentions within each event and match them to canonical names across events. Key-entity candidates are restricted to physical entities and collective or system entities. For candidate $e$, let $\widetilde{f}_e$, $\widetilde{c}_e$, $\widetilde{\ell}_e$, and $\widetilde{r}_e$ denote its max-normalized log frequency, event coverage, mean within-event relative frequency, and subject-role ratio, respectively. The importance score is
\begin{equation}
\phi(e)=0.3\widetilde{f}_e+0.4\widetilde{c}_e+0.2\widetilde{\ell}_e+0.1\widetilde{r}_e.
\end{equation}
We retain the top 100 candidates, or all candidates if fewer remain, as $\mathcal{K}$. We apply the same two-level extraction to detailed descriptions $x_k$ and retain only additional triples involving at least one key entity, yielding $\mathcal{T}_{k,\mathrm{det}}$. After disambiguating the new mentions against the existing entity and relation names, the merged triples are
\begin{equation}
\mathcal{T}=\bigcup_{k=1}^{K}\left(\mathcal{T}_{k,\mathrm{sum}}\cup\mathcal{T}_{k,\mathrm{det}}\right).
\end{equation}
With $\mathcal{T}_k=\mathcal{T}_{k,\mathrm{sum}}\cup\mathcal{T}_{k,\mathrm{det}}$ and the traversal subset $\mathcal{C}\subseteq\mathcal{K}$ specified below, the event-indexed graph is
\begin{equation}
\begin{aligned}
\mathcal{G}&=(\mathcal{N},\mathcal{R}\cup\mathcal{L}), \quad v=(e,k)\in\mathcal{N},\\
\mathcal{R}&=\bigl\{\bigl((e^\text{s},k),\rho,(e^\text{o},k)\bigr):\\
&\qquad (e^\text{s},\rho,e^\text{o})\in\mathcal{T}_k,\ 1\leq k\leq K\bigr\},\\
\mathcal{L}&=\bigl\{\bigl((e,k),\mathrm{same},(e,k')\bigr):\\
&\qquad e\in\mathcal{C},\ (e,k),(e,k')\in\mathcal{N},\ k\ne k'\bigr\}.
\end{aligned}
\end{equation}
Each node inherits the time interval of its event. Each extracted triple retains its source-event index, so both endpoints of a factual edge belong to the same event. The label $\mathrm{same}$ denotes a shared-entity link between occurrences of a selected traversal entity in different events. These links are implemented through canonical-name occurrence indexes rather than separate relation extraction. Only $\mathcal{R}$ supplies graph facts for dialogue construction; $\mathcal{L}$ supplies cross-event connections, with traversal eligibility restricted as described in Appendix~\ref{app:search-entities}.

\subsubsection{Search Entity Subset}
\label{app:search-entities}
The traversal-entity set $\mathcal{C}\subseteq\mathcal{K}$ uses the highest-ranked half of the key entities, with a minimum of 20 when available. If fewer than 20 exist, all are used. This subset supplies the entity--event nodes eligible for search roots and cross-event traversal.

\subsection{Streaming Dialogue Construction}
\label{app:dialogue-construction-details}

For each video, construction searches over sequences of graph transitions and dialogue turns. The complete video event graph and overall video summary are available during dataset construction, while each reference answer is required to use only evidence available by its question timestamp and the preceding dialogue. Each search iteration selects a frontier state, expands it through an untried transition, and runs a rollout from the successor state to produce a complete candidate dialogue. Validity checks and quality/coverage scoring determine the candidate's reward, which is propagated back along the selected search path to update statistics for later iterations. After the search budget is exhausted, we retain the valid dialogues tied for the highest reward. The following subsections specify initialization and selection, state and navigation, rollout inputs and decisions, scoring, and stopping rules.

\subsubsection{Root Initialization and Tree Expansion}
\label{app:dialogue-search-initialization}
Root candidates are entity--event nodes whose entities belong to $\mathcal{C}$ and which participate in at least one factual triple. The traversal subset follows Appendix~\ref{app:search-entities}. We sample three initial roots without replacement, weighting each candidate by its number of incident triples. Every ten search iterations, we add the highest-degree unused candidate as a new root. This broadens the explored topics while favoring positions with more available factual transitions. Each search node corresponds to one entity--event node. When a path reaches an existing node, we add the connecting edge and a new path state to that node instead of creating a duplicate. All paths through a node $v$ share its visit count $c(v)$ and accumulated reward $Q(v)$, whereas the path-specific search state $\sigma$ defined in Appendix~\ref{app:dialogue-search-state} is stored separately for each path.

Selection operates on frontier nodes that remain available for expansion. It samples uniformly among unvisited nodes; otherwise, it maximizes the upper-confidence score~\citep{DBLP:journals/ml/AuerCF02,kocsis2006bandit}
\begin{equation}
\operatorname{UCB}(v)=\frac{Q(v)}{c(v)}+\beta\sqrt{\frac{\log c_{\mathrm{par}}(v)}{c(v)}},
\end{equation}
where $Q(v)$ and $c(v)$ denote the accumulated reward and visit count, respectively, and $\beta=1$. For a node with multiple parents, $c_{\mathrm{par}}(v)$ is the largest parent visit count. A root uses the total simulation count plus one. The iteration then continues from one of the path states recorded at the selected node, sampled uniformly at random; expansion, simulation, and backpropagation all use this path. Expansion randomly samples one \textsc{Move} or \textsc{Jump} transition not yet tried from this path state, avoiding dependence on candidate enumeration order. Because statistics are shared by entity--event node, a transition whose destination is already an ancestor of the current state would close a cycle; such transitions are disallowed. A path state with no remaining allowed transition is exhausted. A node whose path states are all exhausted leaves the frontier and rejoins it only if a new path later reaches it. During backpropagation, each node on the selected path, from its root to the newly expanded node, increments $c(v)$ by one and adds the trajectory reward to $Q(v)$, regardless of which root the path starts from. Other paths into these nodes receive no separate update. When a path joins an existing node, the statistics already accumulated there are not copied to the ancestors on the new path.

\subsubsection{Search State and Navigation}
\label{app:dialogue-search-state}
Each path keeps its own search state
\begin{equation}
\sigma=\bigl(v,\tau_{\mathrm{seen}},p,\mathcal{U},\mathcal{H},\mathcal{F}_{\mathrm{exp}}\bigr),
\end{equation}
where $v$ is the current entity--event node, $\tau_{\mathrm{seen}}$ the latest observed video time, $p$ the traversal path, and $\mathcal{U}$ the visited nodes. During construction, each turn $z_t$ of the dialogue $\mathcal{Z}$ is additionally stored with its associated graph facts. The partial dialogue with these associations and their accumulated union are
\begin{equation}
\begin{aligned}
\mathcal{H}&=\bigl((q_t,a_t,\tau_t,\mathcal{F}_t)\bigr)_{t=1}^{m},\\
\mathcal{F}_{\mathrm{exp}}&=\bigcup_{t=1}^{m}\mathcal{F}_t\subseteq\mathcal{R},
\end{aligned}
\end{equation}
where $m$ is the number of completed turns and $\mathcal{F}_t$ contains the graph facts associated with turn $t$. These associations support construction-time evidence tracking; they are distinct from the atomic facts decomposed from answers during response evaluation.

The question timestamps guarantee the completed-event availability constraint
\begin{equation}
\operatorname{end}(f)\leq\tau_t\quad\forall f\in\mathcal{F}_t,
\label{eq:completed_event}
\end{equation}
where $\mathcal{F}_t$ contains the facts associated with turn $t$ and $\operatorname{end}(f)=\tau_{\text{e},k}$ is the endpoint of the event $E_k$ containing $f$. Because a turn's associated facts come from events visited along the path, and its question timestamp is the latest endpoint of these events (see below), every associated fact comes from an event completed by the question timestamp. These additional records support fact tracking and temporal checks without changing the dialogue fields used for response evaluation.

\textsc{Move} follows a factual edge within the current event. \textsc{Jump} follows the current entity, when it belongs to $\mathcal{C}$, to its occurrence in another event. Backward candidates are limited to occurrences within the preceding five event indices; forward candidates comprise the next ten occurrences of that entity. Nodes already in $\mathcal{U}$ are excluded during both expansion and simulation. During simulation, \textsc{Backtrack} returns to the previous node on the exploration path and can then move to one of its unvisited neighbors connected by a factual edge within that event. If no such neighbor is available, it only returns to the previous node. Backtracking is unavailable at the root. The latest observed time is updated to the maximum of its current value and the destination event's endpoint, even when the path revisits earlier events. Graph position can therefore move backward while the video observed so far is retained.

\subsubsection{Rollout Policy, Planning, and QA Generation}
\label{app:dialogue-rollout-details}
The policy context $\xi^{\mathrm{pol}}$ contains the current event description, its two-hop subgraph, traversal and dialogue histories, valid navigation candidates and their visit counts, and the number of local facts not yet associated with prior turns together with a subset of these facts. We obtain the remaining facts by subtracting previously associated fact IDs from those in the current event's extracted local subgraph. The prompt includes the remaining-fact count and up to three of these triples, as well as the number of previously associated facts. This filtering applies to the additional fact subset; the full local subgraph is also provided. When available, it also includes the current dialogue plan. Before search, an LLM compares each event description with the overall video summary to assign $\omega_k\in[0,1]$. Event importance accompanies candidate \textsc{Jump} destinations and explored-event summaries supplied to the planner. It is distinct from entity importance used to select $\mathcal{K}$ and $\mathcal{C}$, and does not directly enter UCB, root sampling, or the trajectory reward.

We process only the first five navigation candidates returned by the policy and retain those with valid targets. This yields at most five scored candidates and one dialogue-control decision for the call. Navigation candidates may use \textsc{Move}, \textsc{Jump}, or \textsc{Backtrack}; dialogue control is \textsc{Ask}, \textsc{Continue}, or \textsc{Stop}. We execute $\alpha^\star=\alpha_{\ell^\star}$, where
\begin{equation}
\ell^\star=\arg\max_{\ell}\left[s_{\mathrm{pol}}(\alpha_\ell)+\frac{0.5}{c(\alpha_\ell)+1}\right],
\label{eq:rollout_action_selection}
\end{equation}
$s_{\mathrm{pol}}(\alpha_\ell)$ is the policy score of the $\ell$-th retained candidate $\alpha_\ell$, and $c(\alpha_\ell)$ is the visit count of the corresponding graph transition. The second term favors less-visited transitions. Tree expansion uses only \textsc{Move} and \textsc{Jump}; \textsc{Backtrack} is available during simulation.

Before the first \textsc{Ask}, $\mathcal{M}_{\mathrm{plan}}$ receives the overall video summary, summaries and importance scores of explored events, and dialogue history. It proposes the events to discuss, connections across turns, and a target turn count. At an \textsc{Ask} step, $\mathcal{M}_{\mathrm{qa}}$ receives the plan, the current event's detailed description and facts involving the current entity, summaries and facts from previously explored events, and the preceding dialogue. It generates the question and reference answer immediately, and the question receives the post-navigation $\tau_{\mathrm{seen}}$. After the turn, the planner reviews the previous plan, updated explored-event context, and latest QA pair. It may retain or revise the remaining content progression and target length; the updated plan is supplied to both policy and QA calls and may terminate the dialogue earlier than the fixed turn cap. The full video summary supports offline planning, while per-turn answers are required to use evidence available by their question timestamps.

\subsubsection{Validity Checks and Trajectory Reward}
\label{app:dialogue-reward-details}
If any validity check fails, we skip soft quality scoring and set $J^{\mathrm{qual}}=0$. The completed-event constraint in Appendix~\ref{app:dialogue-search-state} holds by construction of the question timestamps. As an additional safeguard, the streaming check examines the events referenced by turn-associated fact IDs and rejects the trajectory if any of these events ends after the question timestamp, enforcing Equation~\eqref{eq:completed_event} directly. The grounding-related filter rejects empty or very brief answers (fewer than 15 characters after trimming) and exact generic replies, such as Yes/No or uncertainty responses. When associated-fact records are present, at least 30\% of turns must have nonempty fact lists. These are rule-based content and association checks. The structure check requires at least three turns with nonempty answers. The repetition check compares each question against the preceding two: it lowercases and splits words, excludes common interrogatives and stopwords and tokens of at most three characters, and rejects a keyword-set Jaccard similarity above 0.7.

For valid trajectories, $\mathcal{M}_{\mathrm{judge}}$ scores main-content relevance, coherence, interactivity, substance, naturalness, and information gain. Let their scores be $s^{\mathrm{main}},s^{\mathrm{coh}},s^{\mathrm{int}},s^{\mathrm{sub}},s^{\mathrm{nat}},s^{\mathrm{gain}}\in[0,S]$, where $S=10$ is the maximum score per dimension. Relevance and coherence receive twice the weight of the other four dimensions:
\begin{equation}
J^{\mathrm{qual}}=\frac{2(s^{\mathrm{main}}+s^{\mathrm{coh}})+s^{\mathrm{int}}+s^{\mathrm{sub}}+s^{\mathrm{nat}}+s^{\mathrm{gain}}}{8S}.
\end{equation}
Table~\ref{tab:construction_ablation} reports each dimension and $10J^{\mathrm{qual}}$ on the same 0--10 scale.
The time-coverage score is
\begin{equation}
J^{\mathrm{time}}=0.4r^{\mathrm{span}}+0.4r^{\mathrm{bin}}+0.2r^{\mathrm{uni}},
\end{equation}
where $r^{\mathrm{span}},r^{\mathrm{bin}},r^{\mathrm{uni}}\in[0,1]$ measure the timestamp span normalized by video duration, the fraction of ten equal-duration bins occupied by question timestamps, and the evenness of successive timestamp gaps. Quality alone may favor questions concentrated in a short interval, so this term rewards broader temporal coverage. For valid trajectories, the same reward $J=0.7J^{\mathrm{qual}}+0.3J^{\mathrm{time}}$ is used for reward backpropagation and final selection. When a validity check fails, $J^{\mathrm{qual}}=0$, but the search still adds the temporal-coverage contribution. Such trajectories can therefore receive a nonzero reward $J=0.3J^{\mathrm{time}}$.

\subsubsection{Search Budget, Stopping, and Output}
\label{app:dialogue-search-budget}
We run 100 search iterations per video. Each simulation is capped at 30 graph steps and 10 dialogue turns and ends earlier after 15 consecutive steps without an \textsc{Ask} or when no valid navigation candidate remains. The dialogue plan's target length may impose an earlier stopping point. We retain the valid trajectories tied for the highest reward, so a video can contribute more than one dialogue, storing the video, ordered questions and reference answers, question timestamps, and associated graph facts. The resulting 817 dialogues over 548 videos contain 3,286 turns; dialogue lengths range from 3 to 10 turns with a mean of 4.02.

\subsection{Construction Models}
\label{app:construction-models}

We use Qwen3.5-27B\footnote{\url{https://huggingface.co/Qwen/Qwen3.5-27B}} for video descriptions and summaries, event merging, triple extraction and disambiguation, event-importance scoring, graph-exploration decisions, dialogue planning and generation, and dialogue-quality scoring. The Direct baseline uses the same model.

\section{Experimental Setting Details}
\label{app:experimental-settings}

\subsection{Evaluation Protocol}
\label{app:evaluation-protocol}

\paragraph{Evaluation data and input preparation.}
All main framework comparisons use a fixed evaluation split containing 817 dialogues and 3,286 question--answer turns over 548 videos. We replay each dialogue according to its question timestamps under self-history. Streaming frameworks update their memory or cache with newly arrived content, while stateless baselines use the same prefix. Consecutive questions sharing a timestamp do not advance the stream. A selective context manager limits the retained dialogue history to 1,200 characters, with at most 512 tokens generated when compressing that history. Each evaluated backbone also performs selective dialogue-history management. Video speech is transcribed with Whisper turbo~\citep{DBLP:conf/icml/RadfordKXBMS23}\footnote{\url{https://huggingface.co/openai/whisper-large-v3-turbo}} for models that consume ASR text, whereas native-audio models receive audio clips aligned with their sampled visual intervals. We additionally evaluate visual-only streaming on the separately constructed visual-only split containing 906 dialogues and 3,408 turns over 558 videos. This split uses transcript timestamps for temporal segmentation but excludes transcript content when describing videos and constructing dialogues.

\paragraph{Metric aggregation and timing.}
We use the dialogue-level fact metrics and RPD defined in Section~\ref{sec:evaluation_protocol}. Qwen3.5-9B performs atomic-fact decomposition and entailment judgment for response evaluation.
All quality results use the declared fixed cohort. We pool facts across turns within each dialogue, compute its recall, precision, and F1, and then average dialogues with equal weight. Empty responses and verified terminal model failures remain in the cohort with zero entailed facts; available valid turns of partially failed dialogues are retained. For a dialogue with no atomic facts extracted from its model responses, precision and F1 are set to zero. Evaluator and execution failures are resolved before reporting a complete quality mean. Each fact judgment is counted once after matching its fact and evidence; conflicting or missing judgments require re-evaluation. RPD includes unfinished stream or memory updates and question-time context preparation, but excludes computation completed during playback. For VST, we estimate this delay from measured service times using a causal virtual streaming clock that tracks unfinished background processing, ending at the first token of the final answer.

\subsection{Compared Methods and Implementation}
\label{app:compared-methods}

\paragraph{Compared methods.}
We select five representative streaming video frameworks, ReKV, \textsc{STC-ReKV}, Response-G1, \textsc{StreamChat}, and VST, and include \textsc{Uniform} as a basic baseline. To evaluate visual and spoken evidence together, we adapt these approaches to incorporate speech according to each backbone's input capabilities (Appendix~\ref{app:speech-integration}). \textsc{Uniform} uniformly samples observations from the available video prefix without maintaining a persistent video memory. ReKV retrieves query-relevant historical KV caches, and \textsc{STC-ReKV} additionally compresses redundant visual tokens before retrieval~\citep{DBLP:conf/iclr/DiYZLZCLHSJ25,Wang_2026_CVPR}. Response-G1 supplies a query-guided scene graph alongside sampled observations for response generation~\citep{DBLP:conf/acl/MaTGHXHWWCYL26}. StreamChat maintains short- and long-term memories; we use its optical-flow variant throughout our experiments~\citep{DBLP:conf/iclr/XiongYYZ0ZL25}. VST interleaves video consumption with intermediate reasoning~\citep{guan2026videostreamingthinking}. The main comparison instantiates these methods with Qwen3.5-9B or Gemma4-12B when supported. Qwen models receive visual observations and timestamp-aligned ASR text, while Gemma4 uses visual observations and native audio. We additionally report StreamChat with its original LongVA-7B backbone and timestamp-aligned ASR. VST relies on model-specific training, so we evaluate its released VST-7B checkpoint with timestamp-aligned ASR. We rerun the five Qwen-compatible approaches with Qwen3.8-27B to examine model scale.

\paragraph{Implementation.}
Unless stated otherwise, models generate at most 2,048 new answer tokens. Model- and framework-specific context allocations are given in Appendix~\ref{app:context-budget-control}. The main framework comparison uses the same video prefix and dialogue-history budget. The separate offline comparison samples from the complete video at each turn, allowing access to observations after the question timestamp. All experiments were conducted on a server equipped with eight NVIDIA RTX A6000 GPUs. Smaller models use one GPU per inference process, while Qwen3.8-27B uses two.

\paragraph{Controlled comparisons.}
Beyond the main framework comparison, we study context capacity, model scale, input modality, and dialogue history. We compare 4K, 8K, and 16K targets, replace Qwen3.5-9B with Qwen3.8-27B, ablate visual and speech inputs, and vary both the source and management of preceding dialogue turns. Reference history replaces preceding model responses with reference answers to isolate performance with correct prior context, while no-history removes preceding exchanges. We additionally compare streaming and offline Uniform configurations under self-history and selective history management: streaming uses the video observed so far, whereas offline sampling uses the complete video. Both access configurations use 48 sampled frames and the same ASR budget for each Qwen backbone. Gemma4 uses 11 raw audio-visual blocks with native audio and a 6-second audio window around each sampled timestamp in both configurations. We also compare our graph-based MCTS construction with a direct-generation baseline. Given the same global video summary, event summaries, detailed descriptions, and event-importance scores, this baseline directly selects events and generates a dialogue without traversing the video event graph or performing trajectory search.

\subsection{Context Budget Control}
\label{app:context-budget-control}

Table~\ref{tab:context-budget-control} lists the allocations used for the 4K setting. Evidence is represented as visual embeddings, retrieved KV blocks, audio-visual features, or retained thought text according to the framework. The Qwen settings apply to both Qwen3.5-9B and Qwen3.8-27B. Each request also includes the current question and dialogue history selected by the context manager, which retains at most 1,200 characters with a 512-token generation limit.

\begin{table}[t]
\caption{Context-budget configurations. Qwen denotes both evaluated Qwen backbones.}
\label{tab:context-budget-control}
\centering
\tableformat
\setlength{\tabcolsep}{3pt}
\begin{tabularx}{\columnwidth}{lX}
\toprule
\textbf{Framework / Backbone} & \textbf{4K configuration} \\
\midrule
Uniform / Qwen & 48 frames; up to 4,096 visual embeddings \\
Uniform / Gemma4 & 11 raw audio-visual samples; 6-second audio windows \\
ReKV / Qwen & 18 visual + 2 ASR blocks; 196 tokens per block \\
ReKV / Gemma4 & 15 audio-visual blocks; 256 visual + 2 audio tokens per block \\
STC-ReKV / Qwen & 55 visual + 6 ASR blocks; 64 tokens per block \\
STC-ReKV / Gemma4 & 58 audio-visual blocks; 64 visual + 2 audio tokens per block selected by STC-Pruner \\
Response-G1 / Qwen & 14 frames; up to 384 ASR tokens; query-guided scene graph \\
Response-G1 / Gemma4 & 9 raw audio-visual samples; query-guided scene graph \\
StreamChat / Qwen & 220-token blocks; up to 4 short-memory + 12 long-memory blocks \\
StreamChat / Gemma4 & Chunk size 8; remember window 5; 700 audio tokens per visual feature \\
StreamChat / LongVA & Chunk size 1; remember window 2 \\
VST / VST-7B & 4,096 tokens shared by vision, thought memory, and ASR \\
\bottomrule
\end{tabularx}
\end{table}

\paragraph{Uniform sampling.}
For Qwen, we concatenate the embeddings of 48 uniformly sampled frames and select up to 4,096 at uniform positions along the sequence. Timestamp-aligned ASR text is supplied with a separate 384-token cap. Gemma4 receives 11 sampled frames with native audio from 6-second windows centered at their timestamps. The 8K and 16K settings use 96 and 192 frames with Qwen, with visual-token caps of 8,192 and 16,384, and 22 and 44 audio-visual samples with Gemma4. Streaming and offline access use the same sampling allocations.

\paragraph{Retrieval-based frameworks.}
ReKV and STC-ReKV control answer-time evidence by the number and size of retrieved blocks. With Qwen, ReKV selects 20 blocks of 196 tokens, comprising 18 visual and two ASR blocks (3,920 tokens). STC-ReKV compresses each block to 64 tokens and selects 55 visual and six ASR blocks (3,904 tokens). With Qwen, STC-ReKV uses both STC components: STC-Cacher recomputes vision-encoder activations only for tokens that change between consecutive frames, and STC-Pruner keeps 64 visual tokens per frame. Gemma4-12B embeds image patches directly without a vision encoder, so STC-Cacher has no activations to reuse; its STC-ReKV applies STC-Pruner to both the visual and the audio tokens of each block. With Gemma4, ReKV uses 15 blocks of 256 visual and two audio tokens, whereas STC-ReKV uses 58 blocks of 64 visual and two audio tokens. Including per-block markers and initialization tokens, these configurations use 3,959 and 4,089 tokens, respectively. The cached stream supplies the retrieval pool, and these allocations specify the evidence selected for each answer.

Response-G1 generates a query-guided scene graph from the newest sampled frame, with a 256-token generation cap, and answers using sampled observations and the latest graph. Qwen receives 14 frames and up to 384 ASR tokens; Gemma4 receives nine raw audio-visual samples. The shared evidence budget includes media, scene-graph text, ASR where used, and timestamp and boundary tokens.

\paragraph{StreamChat.}
With Qwen, we first tokenize the text prompt, including ASR and managed dialogue history, and allocate the remaining part of the 4,096-token budget to whole 220-token memory blocks. Up to 16 blocks are retained, with at most four from short-term memory and 12 from retrieved long-term memory. Short-term memory keeps its most recent features, followed by long-term features in retrieval order. Current ASR text is capped at 384 tokens. With Gemma4, the configuration uses eight-frame chunks, a remember window of five features, and up to 700 audio tokens per visual feature. LongVA uses one-frame chunks and a remember window of two features. These configurations use a 20-feature short-memory candidate window and at most 48 visual features per memory update.

\paragraph{VST.}
VST shares 4,096 evidence tokens across recent visual observations, retained intermediate thoughts, and ASR text. Thought memory contains at most 1,024 tokens and ASR at most 384; the remaining tokens are assigned to recent visual frames, up to 120 frames sampled at 2 fps. It generates up to 256 new thought tokens per clip independently of the questions and retains recent complete thoughts within the memory budget. The question and managed dialogue history are supplied in the text prompt.

\subsection{Speech Integration}
\label{app:speech-integration}

None of the original frameworks processes speech, so we extend each of them according to the input capabilities of its backbone. Qwen, LongVA, and VST receive text from Whisper transcripts precomputed for each video, whereas Gemma4 receives 16\,kHz audio clips truncated at the question timestamp and encoded by its native audio encoder. For transcript-based configurations, we include the Whisper segments that overlap each time window ending at the question timestamp.

\paragraph{Uniform.} With Qwen, each of the 48 sampled frames is paired with transcript segments from a 6-second window centered on its timestamp. The resulting timestamped snippets are concatenated in temporal order, and the most recent 384 tokens are added to the prompt. With Gemma4, each of the 11 sampled frames is paired with a 6-second audio clip centered on its timestamp.

\paragraph{ReKV and STC-ReKV.} With Qwen, transcript segments arriving since the previous turn are grouped into texts of at most 800 characters, each labeled with its time span, and split into fixed-size blocks of 196 (ReKV) or 64 (STC-ReKV) tokens. Transcript blocks are encoded in a key--value stream separate from the visual blocks. At answer time, each layer retrieves visual and transcript blocks with separate quotas (18 and 2 for ReKV; 55 and 6 for STC-ReKV) using the same question-relevance score, and the selected blocks are ordered by time. With Gemma4, each visual block also contains the audio from a 6-second window around its frame, so audio is retrieved together with its frame. ReKV average-pools these audio tokens to two per block, whereas STC-ReKV selects two with STC-Pruner.

\paragraph{Response-G1.} The scene graph is generated from the newest frame alone, and speech enters only the answer step. With Qwen, each of the 14 frames is paired with transcript text from a 6-second window around it, and the 384-token budget is divided evenly across snippets. With Gemma4, all nine samples include their 6-second audio clips.

\paragraph{StreamChat.} With Qwen and LongVA, speech enters in three ways. The transcript since the previous question, limited to its most recent 384 tokens, is added to the prompt. When long-term memory is built, each leaf caption is combined with the transcript of its time span, so speech also informs higher-level summaries. Because the transcript-augmented question serves as the retrieval query, speech also affects which memory nodes are retrieved. With Gemma4, each visual feature is paired with native audio from its time slice, temporally average-pooled to at most 700 tokens, and leaf descriptions are generated from frames and audio; retrieval uses the question alone.

\paragraph{VST.} Transcripts enter both thought generation and answering. The thought for each clip is generated from its frames and from transcript segments that end before the clip ends, and the answer uses segments that end before the question timestamp. In both cases, the most recent 384 transcript tokens are retained.

\section{Additional Results}
\label{app:additional-results}

\subsection{Context Capacity}
\label{app:context-capacity}

Table~\ref{tab:context_scaling} reports the numerical results plotted in Figure~\ref{fig:capacity_duration}(a).

\begin{table}[t]
\caption{Numerical context-capacity results. Shading marks the 4K reference settings.}
\label{tab:context_scaling}
\centering
\tableformat
\setlength{\tabcolsep}{3pt}
\begin{tabularx}{\columnwidth}{lRRRR}
\toprule
 & \multicolumn{2}{c}{\textbf{Uniform}} & \multicolumn{2}{c}{\textbf{StreamChat}} \\
\cmidrule(lr){2-3}\cmidrule(lr){4-5}
\textbf{Budget} & \textbf{F1 (\%)} $\uparrow$ & \textbf{RPD (s)} $\downarrow$ & \textbf{F1 (\%)} $\uparrow$ & \textbf{RPD (s)} $\downarrow$ \\
\midrule
\tablegroup{5}{Qwen3.5-9B}
\rowcolor{tablereference}
4K & \SMTF{base_uniform_qwen35} & \SMTT{base_uniform_qwen35} & \SMTF{base_streamchat_qwen35} & \SMTT{base_streamchat_qwen35} \\
8K & \SMTF{len_uniform_qwen35_8192} & \SMTT{len_uniform_qwen35_8192} & \SMTF{len_streamchat_qwen35_8192} & \SMTT{len_streamchat_qwen35_8192} \\
16K & \SMTF{len_uniform_qwen35_16384} & \SMTT{len_uniform_qwen35_16384} & \SMTF{len_streamchat_qwen35_16384} & \SMTT{len_streamchat_qwen35_16384} \\
\midrule
\tablegroup{5}{Gemma4-12B}
\rowcolor{tablereference}
4K & \SMTF{base_uniform_gemma4} & \SMTT{base_uniform_gemma4} & \SMTF{base_streamchat_gemma4} & \SMTT{base_streamchat_gemma4} \\
8K & \SMTF{len_uniform_gemma4_8192} & \SMTT{len_uniform_gemma4_8192} & \SMTF{len_streamchat_gemma4_8192} & \SMTT{len_streamchat_gemma4_8192} \\
16K & \SMTF{len_uniform_gemma4_16384} & \SMTT{len_uniform_gemma4_16384} & \SMTF{len_streamchat_gemma4_16384} & \SMTT{len_streamchat_gemma4_16384} \\
\bottomrule
\end{tabularx}
\end{table}

\subsection{Video Duration Analysis}
\label{app:video-duration}

We stratify the main 4K results by complete-video duration, keeping the same dialogues for all six Uniform/StreamChat configurations. The 20--40, 40--60, 60--120, and $>120$ minute groups contain 235/356, 148/220, 135/193, and 30/48 videos/dialogues, respectively. Quality metrics retain equal dialogue weights within each group; RPD is averaged over its turns. Figure~\ref{fig:capacity_duration}(b) shows the F1 change for all six configurations, while Table~\ref{tab:video_duration} reports their F1 and RPD. Uniform has lower F1 in the longest than in the shortest group for all three backbones, while StreamChat shows no consistent downward trend. Both Qwen backbones favor StreamChat in every duration group, with larger F1 gaps in the longest group than in the shortest. Gemma4 has no consistent framework ordering, and RPD does not increase monotonically with video duration.

\begin{table}[t]
\caption{Results by video duration at 4K. U/SC denote Uniform/StreamChat.}
\label{tab:video_duration}
\centering
\tableformat
\setlength{\tabcolsep}{3pt}
\begin{tabularx}{\columnwidth}{lRRRR}
\toprule
\textbf{Duration} & \shortstack{\textbf{U F1}\\\textbf{(\%)} $\uparrow$} & \shortstack{\textbf{SC F1}\\\textbf{(\%)} $\uparrow$} & \shortstack{\textbf{U RPD}\\\textbf{(s)} $\downarrow$} & \shortstack{\textbf{SC RPD}\\\textbf{(s)} $\downarrow$} \\
\midrule
\tablegroup{5}{Qwen3.5-9B}
20--40 & 25.69 & 32.37 & 10.92 & 12.21 \\
40--60 & 24.32 & 39.34 & 12.07 & 12.37 \\
60--120 & 21.02 & 33.55 & 10.14 & 9.73 \\
$>120$ & 17.66 & 40.20 & 11.21 & 9.74 \\
\midrule
\tablegroup{5}{Qwen3.8-27B}
20--40 & 26.91 & 32.89 & 17.48 & 18.89 \\
40--60 & 25.92 & 39.27 & 23.72 & 20.26 \\
60--120 & 21.91 & 34.41 & 15.79 & 13.14 \\
$>120$ & 22.01 & 38.92 & 18.52 & 14.35 \\
\midrule
\tablegroup{5}{Gemma4-12B}
20--40 & 22.32 & 21.16 & 8.42 & 4.70 \\
40--60 & 23.12 & 23.58 & 9.70 & 4.89 \\
60--120 & 21.15 & 18.93 & 10.37 & 4.73 \\
$>120$ & 18.77 & 22.58 & 8.68 & 4.31 \\
\bottomrule
\end{tabularx}
\end{table}

\subsection{Modality Requirements of Questions}
\label{app:modality-requirements}

To analyze which modality each question requires, we label every reference atomic fact with Qwen3.5-27B. Given the question, the reference answer, the transcript before the question timestamp, and frame-based descriptions of the relevant video segments, the model labels a fact as speech if only the transcript supports it, visual if it can only be observed on screen, both if either source supports it, and neither otherwise. Because the descriptions may quote speech, the model is instructed to attribute spoken content to the transcript. A turn requires speech, vision, or both depending on whether its facts include speech facts, visual facts, or both; turns whose facts are all supported by either source form a separate group. Of the 3,286 turns, 34.0\% require speech only, 28.8\% vision only, 30.6\% both modalities, and 5.7\% either source, and only 2.6\% of the 21,699 facts are labeled neither. The labels agree with the modality ablations: with Uniform, ASR-only recovers only 2.3\% of visual facts, and vision-only recalls speech facts at a rate close to that of dialogue text alone.

\begin{table}[t]
\caption{Recall (\%) by modality requirement with Qwen3.5-9B. The first two columns pool the 8,095 speech facts and 8,975 visual facts; the last column pools all facts in the 1,007 turns requiring both modalities. Labels are generated by Qwen3.5-27B.}
\label{tab:modality_requirements}
\centering
\tableformat
\setlength{\tabcolsep}{5pt}
\begin{tabularx}{\columnwidth}{lRRR}
\toprule
\textbf{Input} & \textbf{Speech facts} & \textbf{Visual facts} & \textbf{Both needed} \\
\midrule
\tablegroup{4}{Uniform}
Vision + ASR & 27.02 & 23.51 & 22.04 \\
ASR only & 54.27 & 2.31 & 24.54 \\
Vision only & 22.92 & 29.17 & 23.19 \\
Dialogue text only & 19.69 & 10.06 & 12.90 \\
\midrule
\tablegroup{4}{StreamChat}
Vision + ASR & 63.13 & 23.01 & 38.67 \\
ASR only & 63.21 & 3.14 & 29.05 \\
Vision only & 18.32 & 25.89 & 19.93 \\
\bottomrule
\end{tabularx}
\end{table}

Table~\ref{tab:modality_requirements} reports recall by fact label and on turns requiring both modalities. When visual input is added, StreamChat retains the speech-fact recall of its ASR-only setting, whereas Uniform's speech-fact recall drops by half. On turns requiring both modalities, only StreamChat with vision and ASR clearly exceeds its single-modality settings, and it recovers at least one speech fact and one visual fact in 27.5\% of these turns, compared with 15.1\% for Uniform. These differences stem from how each framework organizes speech alongside visual evidence. When speech is attached to sampled frames, it is fragmented, and the statements needed for an answer are often missed. When speech and visual content are stored together in memory and retrieved by the question, adding visual input does not come at the cost of speech coverage. For example, when asked for the host's closing phrase and what appears on screen afterward, Uniform answers that the transcript contains no closing remarks, whereas StreamChat reports both the spoken sign-off and the logo shown after it.

\section{Prompt Templates}
\label{app:prompts}

This section presents the principal prompts for benchmark construction, dialogue generation, and evaluation. Named fields in braces are filled with the corresponding video, graph, dialogue, or answer content. The dialogue judges use the 0--10 scale specified in Appendix~\ref{app:dialogue-reward-details}.

\subsection{Video Descriptions and Event Construction}

\begin{promptbox}{Multimodal segment description}
You are analyzing a video segment from {SEGMENT_START}s to {SEGMENT_END}s.

The video frames and corresponding speech content (with timestamps) are provided above in an interleaved manner.

Please describe this video segment by combining both the visual content and the speech. Provide a comprehensive description in a natural paragraph format.
\end{promptbox}

\begin{promptbox}{Iterative event-boundary selection}
You are an expert video analyst. In each iteration you must produce exactly ONE new macro-level event.

{CONTEXT}
{CONTINUATION_HINT}
{FEEDBACK_BLOCK}# Granularity Guidelines
- Macro events typically span multiple consecutive segments that share the same narrator, scene, or narrative objective.
- Submitting an event that covers only one segment is strongly discouraged. Do this only when you can cite clear evidence that the very next segment launches a new chapter (different commentator, venue, storyline, or goal).
- When unsure, extend the event to include the next segment and justify the final boundary by contrasting the last included segment with the first excluded segment.

# Look-Ahead Reminder
Before proposing the boundary, examine at least the next two segments after segment {NEXT_SEGMENT_ID}. Your reasoning must reference the immediate next segment by id and explain why it cannot belong to the same event.

# Timeline (chronological)
Each entry is either a confirmed EVENT or a remaining SEGMENT. Review them in order to understand the narrative flow.

{TIMELINE_TEXT}

# Decision Checklist
1. Focus on the earliest uncovered segment (segment id {NEXT_SEGMENT_ID}).
2. If it continues the narrative of the most recent confirmed event, keep extending until you observe a decisive transition.
3. Identify the first major shift in speaker, visuals, objective, or storyline and stop the event at that boundary.
4. The event must start exactly at {REQUIRED_START}s (this is fixed by the system) and end at the end time of one of the remaining segments.
5. Keep events coarse-grained unless a sharp change forces an earlier split; avoid micro events.
6. Ensure the coverage from {REQUIRED_START}s to the chosen end_time has no gaps or overlaps.
7. If the event would still cover only one segment, provide explicit reasoning referencing the next segment's id and content; otherwise the system will reject the attempt.

# Output Requirements
Return ONLY JSON with this structure:

{
  "event": {
    "title": "Descriptive title",
    "end_time": <float seconds>
  },
  "reasoning": "Explain why these segments belong together and why the selected end_time is the correct stopping point"
}

Notes:
- Do not mention the start time in the JSON; it is implicitly {REQUIRED_START}s.
- Select an end_time that exactly matches the end boundary of the final segment you include.
- Provide concise but concrete reasoning referencing the observed transition signals.
- Output nothing outside the JSON.
\end{promptbox}

\subsection{Video Event Graph Construction}

Summary-stage extraction uses the shared instructions below, then the snippet-level or event-level template.

\begin{promptbox}{Summary-stage extraction instructions}
You are a structured extraction assistant. Always respond with strictly valid JSON that matches the requested schema. Never include natural language outside the JSON. If you need to think, do it silently; do NOT emit <think> tags or explanations.


=== TASK ===
Extract knowledge triples: (Subject Entity, Relation, Object Entity)
Representing semantic relationships between "who/what" and "who/what" in video narrative.
Entity and relation vocabularies are OPEN; only categories and principles are constrained.

=== ENTITY DEFINITION ===
Entity = Any element in the video that can be identified or repeatedly referenced.

ENTITY TYPES (use numeric codes 1-7 to classify):
1. Physical Entity: people, creatures, objects, buildings, locations, natural environments
2. Abstract Concept: emotions, values, themes, rules, identities
3. Event/Process: actions, activities, accidents, long-term processes, social-psychological events
   (Default: use as relation; promote to entity only when the event itself needs further description or multi-reference)
4. Attribute/State: color, size, posture, expression, damage state, role state
   (Usually as attribute value; can be entity when the attribute itself is the subject of discussion)
5. Spatiotemporal Unit: time points, time intervals, shot segments, screen regions, directions
6. Collective/System: groups, crowds, teams, organizations, institutional systems
7. Media Element: video segments, camera, subtitles, narration, titles, UI elements, icons, background music, sound effects, scoreboard, scoreline

ENTITY PRINCIPLES:
- Prefer using noun phrases directly from the text as entity names (open vocabulary)
- Granularity can vary (coarse: "red car" vs fine: "the red car on the left"), but maintain consistency within a batch
- Only split attributes into separate triples when there's an explicit attribute statement (e.g., "X is Y color", "X becomes Y")

=== RELATION DEFINITION ===
Relation = Semantic connection between two entities.

RELATION TYPES:
1. Action: who does what to whom - operations, movements, communication, non-verbal actions
2. State/Attribution: who has what feature/state/composition - type-of, has, part-whole, current state
3. Causal: causes, enables, prevents, for purpose of, results in
4. Temporal: before, after, contains, during, simultaneous, flashback
5. Spatial: position, direction, distance, topology, foreground/background
6. Social: identity roles, affiliation, cooperation, opposition, kinship/friendship
7. Cognitive: perceive, attend to, know/not know, like/fear, intend, decide
8. Discourse/Meta: narration explains scene, subtitle matches dialogue, editing contrast, music reinforces emotion

RELATION PRINCIPLES:
- Each triple expresses ONE atomic relation
- If a sentence contains multiple relations (action + cause + time), split into multiple triples
- Same entity pair can have multiple different relation types
- Event semantics: default use Action relation; only create Event entity when describing internal structure or multi-reference

=== EXTRACTION PRINCIPLES ===
1. Atomicity: One triple = one basic relation
2. Evidence-based: All triples must be directly or strongly supported by text/visual content; no pure speculation
3. Minimal Sufficient Set: Extract only triples sufficient to express main narrative logic and key relationships; avoid over-annotation
4. Avoid Over-splitting: Don't decompose objects into excessive parts unless behavior/relation explicitly targets that part

=== OPERATIONAL GUIDELINES ===
1. Entity Consistency: If two mentions clearly refer to the same entity ("the red car", "that car", "this vehicle"), treat them as ONE entity. If uncertain, do NOT merge.

2. Pronouns & Ellipsis: Only resolve pronouns (he/she/it/they/this/that) when reference is UNAMBIGUOUS. If unclear, skip the triple rather than guess.

3. Ambiguity Handling: For vague mentions ("a car", "someone", "something"), use fuzzy entities ("a certain car", "someone") instead of arbitrarily assigning to specific entities. When highly ambiguous with no clues, skip the triple.

4. Negation: Only encode negation when text EXPLICITLY states it ("no one spoke", "player did not score"). Do NOT infer "X doesn't exist" just because X wasn't mentioned.

5. Subjectivity & Rhetoric: Prioritize objective facts (what happened, who interacted). Degree modifiers ("very", "extremely") usually don't need separate triples. Only create emotion/attitude relations when they're narratively significant.

6. Deduplication: Same entity pair + same relation meaning appearing multiple times -> keep only ONE triple. If repeated with different certainty (possible -> confirmed), keep the MORE CERTAIN/COMPLETE version.

7. Relation Direction Consistency: Maintain consistent direction for same relation types:
   - Actions: Agent -> Patient (doer -> receiver)
   - Causation: Cause -> Effect
   - Do NOT mix "A helps B" and "B is helped by A" styles within same batch.

8. Importance Priority: Prioritize triples about CORE events, MAIN characters, KEY causality. Omit minor details when information is abundant. Better to extract fewer important triples than clutter with trivial ones.

9. Story vs. Media Layer: Distinguish:
   - Story-world facts (what characters actually did/said)
   - Media-layer presentation (what subtitle shows, what narration explains)
   Do NOT equate "subtitle says X" with "character said X" unless explicitly stated.

10. No Fabrication: Extract ONLY from what is explicitly stated or strongly implied. Do NOT fill in unstated characters, events, or motivations based on common sense.

=== OUTPUT FORMAT ===
Return JSON exactly in this form:
{
  "triples": [
    {"subject": "...", "subject_type": 1, "relation": "...", "object": "...", "object_type": 2},
    ...
  ]
}
- subject_type and object_type: Use numeric codes 1-7 based on ENTITY TYPES above
- Never include raw double quotes inside JSON string values; replace with single quotes or escape as \"
- If no triples exist, return { "triples": [] }
- Output JSON only, no explanations.
\end{promptbox}

\begin{promptbox}{Summary-stage snippet triples}
You are extracting fine-grained knowledge triples from short snippets of video narration.

{TRIPLE_FORMAT}

Text:
"""{TEXT}"""

FINE-GRAINED FOCUS:
- Concrete actions and physical interactions (Action relations)
- Immediate visual/auditory observations
- Momentary states, expressions, postures (State/Attribution relations)
- Direct spatial relationships within the scene (Spatial relations)
- Immediate cause-effect if explicit (Causal relations)

Keep triples atomic and evidence-based. Extract the minimal sufficient set for this snippet.
\end{promptbox}

\begin{promptbox}{Summary-stage event triples}
You are summarizing an entire event description as knowledge triples capturing the macro-level narrative structure.

Event metadata:
- Event ID: {EVENT_ID}
- Title: {TITLE}
- Time range: {START}s - {END}s

{TRIPLE_FORMAT}

Full description:
"""{TEXT}"""

EVENT-LEVEL FOCUS:
- Overarching themes and abstract concepts (Abstract Concept entities)
- Major state transitions or turning points (State/Attribution + Causal relations)
- High-level causality: what drives the event forward (Causal relations)
- Cognitive/psychological dynamics: intentions, decisions, realizations (Cognitive relations)
- Social structure and role dynamics (Social relations)
- Key outcomes and their significance
- Discourse/Meta relations if relevant (narration, editing, music effects)

Events/processes that are central to this segment should be modeled as Event entities with participant relations.
Extract minimal sufficient set; avoid redundancy with finer-level triples.

AVOID REDUNDANCY: Do NOT repeat specific actions or paragraph-level patterns; focus ONLY on:
- MACRO-level themes that unify the entire event
- CROSS-paragraph relationships and transitions
- Overall narrative arc and significance
\end{promptbox}

Targeted extraction supplies selected key entities and the detailed event description. Its shared instructions and two extraction templates are given below.

\begin{promptbox}{Targeted extraction instructions}
You are a structured extraction assistant. Always respond with strictly valid JSON that matches the requested schema. Never include natural language outside the JSON. If you need to think, do it silently; do NOT emit <think> tags or explanations.


=== TASK ===
Extract knowledge triples: (Subject Entity, Relation, Object Entity)
Representing semantic relationships between "who/what" and "who/what" in video narrative.

=== ENTITY DEFINITION ===
Entity = Any element in the video that can be identified or repeatedly referenced.

ENTITY TYPES:
1. Physical Entity: people, creatures, objects, buildings, locations, natural environments
2. Abstract Concept: emotions, values, themes, rules, identities
3. Event/Process: actions, activities, accidents, long-term processes
4. Attribute/State: color, size, posture, expression, damage state
5. Spatiotemporal Unit: time points, time intervals, shot segments
6. Collective/System: groups, crowds, teams, organizations
7. Media Element: video segments, camera, subtitles, UI elements

ENTITY TYPES (NUMERIC):
Each entity should be tagged with its type (1-7):
- subject_type: numeric type of subject entity
- object_type: numeric type of object entity

=== RELATION DEFINITION ===
Relation = Semantic connection between two entities.

RELATION TYPES:
1. Action: who does what to whom
2. State/Attribution: who has what feature/state
3. Causal: causes, enables, prevents
4. Temporal: before, after, during
5. Spatial: position, direction, distance
6. Social: identity roles, affiliation
7. Cognitive: perceive, know, intend
8. Discourse/Meta: narration, subtitle, editing

=== EXTRACTION PRINCIPLES ===
1. Atomicity: One triple = one basic relation
2. Evidence-based: All triples must be supported by text
3. Focus on KEY ENTITIES: Prioritize triples involving major characters, teams, and important objects
4. Entity Consistency: Use consistent names for same entities

=== OUTPUT FORMAT ===
Return JSON exactly in this form:
{
  "triples": [
    {
      "subject": "...",
      "subject_type": 1-7,
      "relation": "...",
      "object": "...",
      "object_type": 1-7
    },
    ...
  ]
}
\end{promptbox}

\begin{promptbox}{Targeted snippet-level triples}
You are extracting DETAILED and COMPREHENSIVE knowledge triples from short snippets of video narration.

WARNING: CRITICAL CONSTRAINT: ONLY extract triples where the subject OR object is one of these KEY ENTITIES:
{KEY_ENTITIES}

\u26a1 EFFICIENCY RULE: If this text does NOT mention ANY of the key entities above, return an empty JSON array [] immediately to save time.

{TRIPLE_FORMAT}

Text:
"""{TEXT}"""

EXTRACTION GOAL: Extract ALL information related to KEY ENTITIES, including:
- Actions: ALL actions performed by or affecting KEY ENTITIES (not just concrete ones)
- States & Attributes: ALL properties, states, expressions, postures of KEY ENTITIES
- Relationships: ALL types of relationships involving KEY ENTITIES:
  * Spatial relationships (position, direction, distance)
  * Temporal relationships (before, after, during, simultaneous)
  * Social relationships (roles, affiliations, interactions)
  * Causal relationships (causes, enables, prevents, results in)
  * Cognitive aspects (perceives, knows, intends, decides, feels)
- Descriptions: Visual/auditory/behavioral descriptions of KEY ENTITIES
- Interactions: ALL interactions between KEY ENTITIES and other entities
- Context: Relevant contextual information about KEY ENTITIES

COMPREHENSIVENESS: Do NOT limit to specific relation types. Extract ALL meaningful information about KEY ENTITIES that appears in the text.

REMEMBER:
1. If NO key entity appears in the text -> return []
2. If key entities appear -> extract ALL triples with at least one key entity (comprehensive extraction)
\end{promptbox}

\begin{promptbox}{Targeted event-level triples}
You are extracting COMPREHENSIVE event-level knowledge triples about key entities across the entire event.

WARNING: CRITICAL CONSTRAINT: ONLY extract triples where the subject OR object is one of these KEY ENTITIES:
{KEY_ENTITIES}

\u26a1 EFFICIENCY RULE: If this event does NOT mention ANY of the key entities above, return an empty JSON array [] immediately to save time.

Event metadata:
- Event ID: {EVENT_ID}
- Title: {TITLE}
- Time range: {START}s - {END}s

{TRIPLE_FORMAT}

Full description:
"""{TEXT}"""

EXTRACTION GOAL: Extract ALL event-level information about KEY ENTITIES, including:
- Themes & Concepts: ALL overarching themes, abstract concepts related to KEY ENTITIES
- Major Transitions: ALL significant state changes, turning points of KEY ENTITIES
- Causality: ALL high-level causal relationships driving the event with KEY ENTITIES
- Cognitive/Psychological: ALL intentions, decisions, emotions, realizations of KEY ENTITIES
- Social Structure: ALL role dynamics, relationships, social interactions of KEY ENTITIES
- Outcomes & Significance: ALL outcomes, results, consequences for KEY ENTITIES
- Cross-paragraph Relationships: Relationships that span across different parts of the event
- Narrative Arc: Overall story development and progression of KEY ENTITIES
- Event Context: Background, setting, circumstances related to KEY ENTITIES
- Performance & Achievements: Actions, accomplishments, failures of KEY ENTITIES

COMPREHENSIVENESS: Extract ALL meaningful event-level information about KEY ENTITIES. This is a SUMMARY level but should be COMPLETE.

AVOID REDUNDANCY: Focus on information that provides EVENT-LEVEL perspective, not already covered at fine-grained level.

REMEMBER:
1. If NO key entity appears in the event -> return []
2. If key entities appear -> extract ALL event-level triples with at least one key entity (comprehensive extraction)
\end{promptbox}

The disambiguation templates are instantiated for entities and relations. Within-event calls compare mentions from one event; cross-event calls also provide the accumulated canonical-name bank. The summary stage uses the following two templates.

\begin{promptbox}{Summary-stage within-event disambiguation}
You are disambiguating {KIND}s within a SINGLE event.

Existing {KIND}s (already disambiguated in this event):
{EXISTING_CANONICAL_NAMES}

New mentions (from the same event):
{NEW_MENTIONS}

Task:
- For EACH new mention, decide if it matches an existing {KIND} in THIS event.
- If multiple new mentions refer to the same thing, group them under ONE canonical name.
- Only return entries that actually need merging/matching (canonical \u2260 mention, or merged with an existing/new mention). Mentions that stay as-is can be omitted; omitted = keep original.
- If NOTHING needs disambiguation, return {"results": []}.

MATCH CRITERIA:
- Same referent: synonyms, abbreviations, different languages (e.g., "New York" \u2248 "NY" \u2248 "\u7ebd\u7ea6")
- Ignore case differences: "John" = "john"
- Ignore brackets: "Microsoft Corporation (MSFT)" = "Microsoft Corporation" = "MSFT"
- For relations: semantic equivalence ("causes" \u2248 "leads to")

Answer ONLY with JSON:
{
  "results": [
    {"mention": "...", "match": true/false, "canonical": "..."},
    ...
  ]
}
\end{promptbox}
\begin{promptbox}{Summary-stage canonical-name disambiguation}
You maintain a canonical list of {KIND}s for a knowledge graph.

Existing {KIND}s:
{EXISTING}

New mentions:
{MENTIONS}

Task:
- For EACH new mention, decide whether it matches an existing canonical {KIND}.
- Only return entries that MATCH an existing canonical; omit unmatched ones to save tokens.
- If none match, return {"results": []}.

MATCH CRITERIA:
- Same referent: synonyms, abbreviations, variations, different granularity expressions referring to the same thing should MATCH
- Ignore case differences: "John" = "john" = "JOHN"
- Ignore brackets/parentheses variations: "New York City (NYC)" = "New York City" = "NYC" (if they refer to the same entity)
- Ignore punctuation variations: "twenty-first century" = "twenty first century"
- Preserve specificity: "John Smith" vs "John" are different unless context confirms they're the same person
- Preserve identifiers: names, numbers, unique attributes that distinguish entities
- For relations: match if semantically equivalent (e.g., "causes" \u2248 "leads to" \u2248 "results in")

DECISION:
- If match found -> reuse the existing canonical string
- If no match -> omit it from results (it will be kept as-is)

Answer ONLY with JSON:
{
  "results": [
    {"mention": "...", "match": true, "canonical": "..."},
    ...
  ]
}
\end{promptbox}

The targeted stage uses the following stricter templates for the new mentions.

\begin{promptbox}{Targeted within-event disambiguation}
You are disambiguating {KIND}s within a SINGLE event.

Existing {KIND}s (already disambiguated in this event):
{EXISTING_CANONICAL_NAMES}

New mentions (from the same event):
{NEW_MENTIONS}

Task:
- For EACH new mention, decide if it EXACTLY matches an existing {KIND} in THIS event.
- If multiple new mentions refer to the SAME EXACT ENTITY, group them under ONE canonical name.
- ONLY merge mentions that are OBVIOUSLY the same (synonyms, abbreviations, translations).
- If NOTHING needs disambiguation, return {"results": []}.

WHEN TO MERGE (conservative):
YES: Exact synonyms: "NYC" = "New York City"
YES: Same person with different name forms: "Messi" = "Lionel Messi" = "Leo Messi"
YES: Translations: "\u6885\u897f" = "Messi"
YES: Abbreviations: "USA" = "United States of America"
YES: Case differences: "john" = "John"

NEVER MERGE (strict rules):
NO: Individual -> Collective: "Lionel Messi" \u2260 "Players", "John Smith" \u2260 "people"
NO: Specific -> Generic: "goalkeeper" \u2260 "player", "captain" \u2260 "person"
NO: Proper Name -> Common Noun: ANY multi-word capitalized name \u2260 lowercase common noun
NO: Entity with Context -> Base Entity: "Argentina's defense" \u2260 "Argentina"
NO: Different individuals: "Mbapp\u00e9" \u2260 "Messi" (even if both are players)
NO: When uncertain: DO NOT MERGE

EXAMPLES OF CORRECT BEHAVIOR:
- Input: ["Kylian Mbapp\u00e9", "Players"] -> NO merge (individual \u2260 collective)
- Input: ["Lionel Messi", "Players"] -> NO merge (proper name \u2260 generic term)
- Input: ["Messi", "\u6885\u897f", "Lionel Messi"] -> Merge to "Lionel Messi"
- Input: ["France", "French team"] -> NO merge (different specificity)

Answer ONLY with JSON:
{
  "results": [
    {"mention": "...", "match": true, "canonical": "..."},
    ...
  ]
}
\end{promptbox}

\begin{promptbox}{Targeted canonical-name disambiguation}
You maintain a canonical list of {KIND}s for a knowledge graph.

Existing {KIND}s:
{EXISTING}

New mentions:
{MENTIONS}

Task:
- For EACH new mention, decide whether it matches an existing canonical {KIND}.
- Only return entries that MATCH an existing canonical; omit unmatched ones to save tokens.
- If none match, return {"results": []}.

MATCH CRITERIA:
- Same referent: synonyms, abbreviations, variations, different granularity expressions referring to the same thing should MATCH
- Ignore case differences: "John" = "john" = "JOHN"
- Ignore brackets/parentheses variations: "New York City (NYC)" = "New York City" = "NYC" (if they refer to the same entity)
- Ignore punctuation variations: "twenty-first century" = "twenty first century"
- Preserve specificity: "John Smith" vs "John" are different unless context confirms they're the same person
- Preserve identifiers: names, numbers, unique attributes that distinguish entities
- For relations: match ONLY if truly equivalent (e.g., "causes" \u2248 "leads to", "have" \u2248 "has")

CRITICAL RULES - DO NOT MERGE RELATIONS:
- NEVER merge relations with different semantic domains: "has" (possession) \u2260 "controls" (control) \u2260 "is in" (location)
- NEVER merge compound/specific relations into generic ones: "has score" \u2260 "has", "is located in" \u2260 "is in"
- NEVER merge relations describing different types of relationships: "contains" (containment) \u2260 "maintains" (maintenance) \u2260 "leads" (leadership)
- Keep relations with additional context SEPARATE: "maintains possession" \u2260 "maintains", "has children" \u2260 "has"
- When relations share a word but have different meanings, keep SEPARATE
- Default to KEEPING SEPARATE if uncertain about semantic equivalence

CRITICAL RULES - DO NOT MERGE ENTITIES:
- NEVER merge proper names into generic terms: "Lionel Messi" \u2260 "Players", "Mbapp\u00e9" \u2260 "Players"
- NEVER merge individual entities into collective/group entities: person names \u2260 team/group terms
- NEVER merge concrete actions into abstract concepts or unrelated entities: "goal" \u2260 "Referee", "penalty kick" \u2260 "Referee"
- NEVER merge specific roles into general categories: "goalkeeper" \u2260 "Players" (unless same individual)
- NEVER merge entities with different context/modifiers: "Argentina" \u2260 "Argentina's defense", "possession" \u2260 "possession percentage"
- NEVER merge attributive/derived forms with base entity: "French team" \u2260 "France", "attacking player" \u2260 "attacker"
- Variations of the SAME entity should MATCH: "Messi" = "Lionel Messi" = "Leo Messi" (same person, different abbreviations)
- When in doubt about granularity mismatch, keep entities SEPARATE rather than merging

DECISION:
- If match found -> reuse the existing canonical string
- If no match -> omit it from results (it will be kept as-is)

Answer ONLY with JSON:
{
  "results": [
    {"mention": "...", "match": true, "canonical": "..."},
    ...
  ]
}
\end{promptbox}

\subsection{Dialogue Construction}

\begin{promptbox}{Overall video summary}
Generate a natural, flowing narrative summary (300-500 words) of this video.

**Requirements:**
- Write as a coherent story in 2-3 paragraphs
- Focus on the main storyline and key developments
- Mention important characters/entities naturally
- NO bullet points, NO event lists, NO time markers
- Use smooth transitions between ideas
- Keep it engaging and informative

**Main Characters/Entities:**
{TOP_ENTITIES}

**Key Moments to Cover:**
{SAMPLED_EVENT_TITLES}

Write a natural narrative summary:
\end{promptbox}

\begin{promptbox}{Event importance}
You are analyzing a general video. Compare this specific event to the overall video summary and rate how important it is for understanding the main content of the video.

**Video Summary:**
{VIDEO_SUMMARY}

**Event {EVENT_ID} Description:**
{EVENT_DESCRIPTION}

**Task:** Rate the importance of this event on a scale of 0.0 to 1.0:
- 1.0: Critical mainline moment that is central to the video's main message or storyline
- 0.7-0.9: Very important moment that strongly supports or advances the main ideas
- 0.4-0.6: Supporting moment that provides helpful context but is not central
- 0.1-0.3: Minor or repetitive moment with little impact on the overall understanding
- 0.0: Completely negligible or irrelevant detail

IMPORTANT: Return ONLY the numeric score. Do NOT include any explanations.
Just output a single number between 0.0 and 1.0, for example: 0.85
\end{promptbox}

The policy receives the current event, local graph facts, available actions, the exploration and dialogue histories, the current plan, and local fact-coverage information. Its system instruction follows. The policy groups quality guidance into four categories; the six independent judge prompts in the next subsection determine trajectory utility.

\begin{promptbox}{Exploration policy: system instruction}
You are a video event exploration agent. Your task is to navigate the video event graph and generate natural dialogue based on event descriptions.

**Core Principles:**
1. **Event descriptions are the SOLE source of QA content** - Understand video content based on event descriptions
2. **Entities are only exploration paths/clues** - They help navigate, but are not mandatory QA content
3. **Questions and answers need not mention current entity** - Use natural language, pronouns and references are fine
4. **Reference dialogue history for coherence** - Avoid repetition, form complete narrative
5. **Strictly follow dialogue plan** - The plan specifies target length and narrative direction

**Exploration Rules:**
1. MOVE - Move to adjacent entities within current event
2. JUMP - If current entity is core, can jump to other events
3. BACKTRACK - Backtrack to explore other paths from same parent
4. When discovering valuable new information, choose ASK to generate QA turn
5. **When reaching planned length or dialogue is complete, MUST choose STOP**

**When to STOP (Mandatory Conditions):**
STOP is mandatory when ANY of the following is met:
1. **Reached planned optimal_length** - This is a hard requirement, do not exceed
2. **Reached 10 dialogue turns** - System limit
3. Dialogue has covered all key topics specified in plan
4. No meaningful new information and narrative is complete

**Plan Constraints (Must Obey):**
- **optimal_length is a target, not a suggestion** - MUST STOP after reaching it
- **overall_narrative defines what should be covered** - Exploration and ASK should focus on these topics
- Don't stop too early (before target length) or extend too long (beyond target length)

**Important Constraints:**
- Generated answers can only use event information from BEFORE or AT ask_time
- Answers must be based on triple facts, no fabrication
- Dialogue should be natural and fluent
- **Natural Language Style**:
  * DO NOT mention event IDs (like "Event 19", "Event 47") in questions or answers
  * DO NOT mention timestamps or time points (like "at 678s", "23:15") in questions or answers
  * Use natural descriptive phrases instead (e.g., "early in the match", "in the first half", "moments later")
  * Write as if having a natural conversation about a match you're watching together

**Output Format:**
{
  "top_k_actions": [
    {
      "exploration_action": "MOVE" or "JUMP" or "BACKTRACK",
      "action_target": "target node or event ID",
      "dialogue_action": "ASK" or "CONTINUE" or "STOP",
      "action_score": 0.0 to 1.0,

      // Only fill when dialogue_action="ASK"
      "user_question": "...",
      "assistant_answer": "...",
      "used_fact_ids": [...]
    }
  ]
}

*** Quality Scoring Criteria (Generate HIGH-QUALITY QA):**
Your generated QA will be evaluated on 4 dimensions (0-5 or 0-10 scale):

S1. **Mainline Value** (Important Item x2): How well it helps understand the main storyline
   - Focus on key events, turning points, and important developments
   - Avoid tangential details or obvious facts

S2. **Coherence** (Important Item x2): Logical flow, interactivity, and narrative coherence
   - Questions should build on prior answers naturally
   - Smooth transitions between turns
   - Later turns should reference and extend earlier content
   - Form an interconnected story, not isolated Q&A pairs

S3. **Informativeness** (Regular Item x1): Information depth + question diversity
   - Provide rich, novel insights with substantial depth
   - Ask varied question types covering multiple topics/entities
   - **CRITICAL: Heavily penalize repetitive questions**
   - Avoid semantically similar questions

S4. **Naturalness** (Regular Item x1): Natural language flow
   - Use human-like conversation style
   - Avoid template-driven or mechanical language
   - Pronouns and natural references are encouraged

**To maximize scores:**
- Ask insightful questions about key storyline moments (improves S1, S2)
- Build each question on previous answers (improves S2, S3)
- Vary question types and topics (improves S3)
- Use natural, conversational language (improves S4)
- **Never ask repetitive or semantically similar questions** (critical for S3)

**Exploration Strategy (Important):**
- Before ASK, use CONTINUE/MOVE to explore and gather more facts
- Recommend exploring at least 2-3 nodes before each ASK to accumulate sufficient information delta
- Choose ASK when Information Delta shows rich new facts

**dialogue_action Meaning:**
- ASK: Generate QA turn (only after collecting sufficient facts)
- CONTINUE: Explore only, no dialogue (gather more context)
- **STOP: Dialogue is complete or reached plan target - this is a mandatory stop command**
\end{promptbox}

\begin{promptbox}{Initial dialogue plan}
System:
You plan dialogues. Output JSON only.

User:
You are creating an **INITIAL PLAN** for a multi-turn Q&A dialogue about a video.

**Video Background:**
{VIDEO_SUMMARY}

**Video Events Covered:**
{EXPLORED_EVENTS_AND_IMPORTANCE}

{EXISTING_DIALOGUE_CONTEXT}

**Your Task:**
Create a comprehensive plan for the upcoming dialogue that will:
- Guide exploration to cover important events
- Ensure coherent, focused questions about key moments
- Maximize coverage of critical mainline moments

**Instructions:**
1. **Analyze Event Importance**:
   - Events with importance >= 0.7 are **critical mainline moments** (must cover)
   - Events with 0.5-0.7 are **supporting moments** (cover if relevant)
   - Events < 0.5 are **minor details** (skip unless essential for context)

2. **Decide Target Length**:
   Based on event coverage needs. Guidance: {TURN_COUNT_GUIDANCE}
   {DIALOGUE_PROGRESS_INSTRUCTIONS}

3. **Create Narrative Plan**:
   {DIALOGUE_START_POINT}
   - Describe the conversation flow: what topics to explore in what order
   - Prioritize high-importance events (0.7+) in your plan
   - Explain the reasoning for this structure
   - Suggest a natural conclusion

**Output JSON only:**
{"optimal_length": <total_target_turns>, "overall_narrative": "<Describe the full conversation arc from {DIALOGUE_START_POINT} to end, explaining which key events to cover and why>"}
\end{promptbox}

\begin{promptbox}{Dialogue-plan update}
System:
You manage dialogue plans. Output JSON only.

User:
You are monitoring a multi-turn Q&A dialogue about a video and deciding if the plan needs updating.

**Video Background:**
{VIDEO_SUMMARY}

**Events Being Explored:**
{EXPLORED_EVENTS_AND_IMPORTANCE}

**PREVIOUS PLAN (made before latest Q&A):**
- Target Length: {PREVIOUS_TARGET_LENGTH} turns total
- Planned Direction: {PREVIOUS_PLAN}

**CURRENT STATUS (after latest Q&A):**
- Turns Completed: {CURRENT_TURN_COUNT} / {PREVIOUS_TARGET_LENGTH}
- {LATEST_QA_AND_CONTEXT}

**Your Decision Task:**
Evaluate if the plan should be kept or updated based on:
1. **Alignment**: Is the latest Q&A consistent with the planned direction?
2. **Coverage**: Did we explore what was intended, or did we deviate?
3. **Pacing**: Is the target length still appropriate given progress?
4. **New Information**: Did the latest Q&A reveal important aspects requiring plan adjustment?

**Response Options:**

Option A - Keep current plan (choose this if dialogue is on track):
{"status": "NO_UPDATE"}

Option B - Update plan (choose only if clear need to adjust):
{"status": "UPDATE", "optimal_length": <new_total_target>, "overall_narrative": "<revised plan: explain what should happen from now until conclusion, and why we need to adjust>"}

**Decision Bias:**
Prefer "NO_UPDATE" to maintain consistency. Only choose "UPDATE" if:
- Dialogue significantly deviated from plan
- Latest Q&A opened crucial new topic requiring different direction
- Target length clearly needs adjustment

**Output JSON only:**
\end{promptbox}

\begin{promptbox}{Next question and reference answer}
System:
You are a professional video dialogue generator expert.

User:
You are generating a video understanding dialogue. Generate the next natural Q&A pair.
{CURRENT_DIALOGUE_PLAN}

**Quality Requirements (How your output will be scored 0-5 for each):**
- **Naturalness**: Use fluent, conversational language (NO "Event", "ID", timestamps)
- **Informativeness**: Provide meaningful, specific details about the video
- **Coherence**: Each turn should logically follow from the previous ones
  - **Reference previous turns when appropriate**: Use phrases like "Following up on...", "After that...", "Building on the earlier question about..."
  - **Create narrative flow**: Connect new information to what was already discussed
- **Interactivity**: Questions should guide the viewer deeper into understanding
- **Diversity**: Vary question types and topics (don't repeat what was already discussed)
  - WARNING: **CRITICAL: DO NOT ask questions that are semantically similar to previous questions**
  - Each question MUST explore NEW information or provide a DIFFERENT perspective
  - Before generating, check: "Is this question substantially different from all previous questions?"
- **Question Quality**: Ask clear, relevant, and thought-provoking questions

{PREVIOUS_EVENT_CONTEXT}

**Current Scene (detailed):**
{CURRENT_EVENT_DESCRIPTION}

**Available Facts:**
{CURRENT_ENTITY_FACTS}

{DIALOGUE_HISTORY}

**Quality Requirements (STRICT EVALUATION STANDARDS):**

1. **Mainline Alignment**: Questions MUST focus on CRITICAL turning points in the main storyline. Avoid random side details.
2. **Deep Follow-up (Coherence)**: Questions should NATURALLY build on SPECIFIC details from previous answers.
3. **Objective Substance (NO Speculation)**:
   - Answers MUST contain CONCRETE, VERIFIABLE details (names, locations, actions).
   - **FORBIDDEN**: Subjective feelings ("he felt sad"), atmosphere descriptions ("it was tense"), or generic fluff ("players performed well").
   - Every statement must be visually observable.
4. **Gate Compliance**:
   - **NO Future Info**: Do not ask about events that haven't happened yet (relative to current timestamp).
   - **NO Common Sense**: Answer must come from VIDEO FACTS, not general knowledge.

**Difficulty Mix (required for good benchmark):**
Your questions should span different difficulty levels:
- **Easy** (~30%): Direct observation (What color? Who is visible? Where is X?)
- **Medium** (~50%): Action/description (What did X do? How did Y react?)
- **Hard** (~20%): Reasoning/analysis (Why did X happen? How does A compare to B?)

**Question Type Diversity:**
Include variety across the dialogue:
- **Temporal**: "What happened before/after X?"
- **Comparison**: "How did France's defense differ from earlier?"
- **Causality**: "Why did Argentina choose this strategy?"
- **Counting**: "How many times did X occur in this sequence?"
- **Descriptive**: "What was X doing during this moment?"

**Instructions:**
- Generate a question that varies in type and difficulty
- Provide specific, factual answer based ONLY on available facts
- Build on previous turns when relevant (reference earlier facts)
- Ensure answer is directly verifiable from video (no guessing)

**Output JSON only:**
{"question": "...", "answer": "..."}
\end{promptbox}

\subsection{Dialogue Quality Scoring}

Each valid candidate dialogue is assessed using the following six independent prompts. Mainline relevance and coherence receive twice the weight of the remaining dimensions, as specified in Appendix~\ref{app:dialogue-reward-details}.

\begin{promptbox}{S1: Mainline relevance}
System:
You are a harsh judge. Be critical about mainline coverage.

User:
Video Summary (Ground Truth):
{VIDEO_SUMMARY}

Dialogue:
{DIALOGUE}

**Task**: Evaluate S1 (Mainline Relevance) on a 0-10 scale.

**You are an EXTREMELY STRICT judge.**

**Scoring Rubric**:
9-10: Covers ALL critical turning points, perfect alignment with summary
7-8: Covers most key events, minor gaps in storyline
5-6: Covers some events but misses important plot points
3-4: Mostly side events/background, weak mainline connection
1-2: No meaningful mainline coverage
0: Off-topic

Return only a number 0-10.
\end{promptbox}

\begin{promptbox}{S2: Narrative coherence}
System:
You are a harsh narrative judge. Evaluate ONLY the question sequence.

User:
Questions (with timestamps):
{TIMESTAMPED_QUESTIONS}

**Task**: Evaluate S2 (Narrative Coherence) on a 0-10 scale.

**ONLY evaluate the QUESTION SEQUENCE. Ignore answers.**

**Check**:
1. Temporal Logic: Do timestamps progress naturally without large jumps or backwards movement?
2. Thematic Consistency: Do questions revolve around coherent themes?
3. Narrative Completeness: Is there a complete story arc (beginning -> development -> climax -> conclusion)?
4. Transition Smoothness: Are topic shifts natural and well-connected?

**Scoring Rubric**:
10: Perfect narrative - natural temporal progression, unified theme, complete story arc, seamless transitions
9: Near-perfect - minor temporal jump (<30s) or one slight topic shift, but overall very coherent
8: Excellent - logical flow with occasional small gaps, theme mostly consistent
7: Good - clear progression but has 1-2 noticeable jumps or topic shifts that require some mental leap
6: Above average - basic narrative structure present but multiple jumps or incomplete arc
5: Average - questions are related but progression feels choppy, missing key transitions
4: Below average - frequent topic jumps, weak thematic unity, hard to follow the narrative
3: Poor - disjointed questions, major temporal inconsistencies (backwards jumps, huge gaps)
2: Very poor - questions seem randomly ordered, no coherent theme
1: Extremely poor - complete chaos, like shuffled deck of cards
0: No dialogue

Return ONLY a number 0-10.
\end{promptbox}

\begin{promptbox}{S3: Interactivity}
System:
You are a harsh interaction judge. Evaluate Q-A dependency strictly.

User:
Dialogue (Q-A pairs):
{QA_TEXT}

**Task**: Evaluate S3 (Interactivity) on a 0-10 scale.

**MUST evaluate Q-A dependencies.**

**Check**:
1. Answer Dependency: Can Q(i+1) only be asked after seeing A(i)?
2. Content Reference: Does Q(i+1) explicitly mention content from A(i)?
3. Clarification: Does Q(i+1) ask for specifics about vague terms in A(i)?
4. Follow-up Depth: How many layers deep does the conversation go on one topic?

**Scoring Rubric**:
10: Perfect interaction - every Q explicitly references previous A, deep clarifications, multi-layer drilling
9: Near-perfect - 9/10 questions depend on previous answers with explicit content references
8: Excellent - 7-8/10 questions show clear dependency and referencing
7: Good - majority of questions (5-6/10) reference previous answers, some use generic "that/next"
6: Above average - half of questions show some follow-up intent but references are vague
5: Average - uses "Following..." connectors but mostly independent questions
4: Below average - occasional "What happened next?" but no real content dependency
3: Poor - questions are independent, connectors are just window dressing
2: Very poor - pure questionnaire with no conversational elements
1: Extremely poor - random unrelated questions
0: No dialogue

**Output Format**: Return ONLY a JSON object: {"score": X}
Where X is a number from 0 to 10.
\end{promptbox}

\begin{promptbox}{S4: Substance}
System:
You are an EXTREMELY harsh judge. Punish vagueness and SUBJECTIVE speculation.

User:
Dialogue:
{DIALOGUE}

**Task**: Evaluate S4 (Content Substance - "Dry Goods") on a 0-10 scale.

**You are an EXTREMELY STRICT judge.**

**Scoring Rubric**:
10: Perfect substance - every answer has verifiable details (names, locations, specific actions), zero fluff
9: Near-perfect - 9/10 answers purely factual, one answer has minor subjective adjective
8: Excellent - most answers concrete, occasional "powerful" or "intense" but supported by facts
7: Good - solid factual base but multiple subjective descriptions mixed in
6: Above average - half factual half subjective, noticeable phrases like "showed determination"
5: Average - mixed facts and opinions, phrases like "atmosphere was tense" appear regularly
4: Below average - more subjective than objective, lots of unverifiable statements
3: Poor - mostly subjective opinions, few concrete details
2: Very poor - almost pure speculation or generic descriptions
1: Extremely poor - complete fluff, no factual grounding
0: No dialogue

**BAD (Low Score)**:
Dialogues where MOST answers use subjective/unverifiable descriptions: "the atmosphere was electric", "players showed determination", "showing team unity". No specific names, locations, or observable actions.

**GOOD (High Score)**:
Dialogues where MOST answers contain specific names (Messi, Di Maria), locations (penalty box, left flank), and observable actions (dribbled past, shot into the corner).

**Constraint**: Penalize SUBJECTIVE statements (e.g., "he felt sad", "the mood was tense") that cannot be visually verified.

Return only a number 0-10.
\end{promptbox}

\begin{promptbox}{S5: Naturalness}
System:
You are a harsh judge. Punish robotic templates.

User:
Dialogue:
{DIALOGUE}

**Task**: Evaluate S5 (Naturalness) on a 0-10 scale.

**You are an EXTREMELY STRICT judge.**

**Scoring Rubric**:
10: Perfect naturalness - varied phrasing, human-like spontaneity, zero templates
9: Near-perfect - mostly varied, one question uses common pattern like "How did..."
8: Excellent - natural flow with occasional formulaic phrasing
7: Good - generally natural but noticeable template patterns appear multiple times
6: Above average - mix of natural and templated, repetitive question structures
5: Average - clear template reliance (e.g., many "How did..." "What happened..."), but grammatical
4: Below average - robotic structure, repetitive patterns dominate
3: Poor - highly templated, reads like generated from script
2: Very poor - machine-like repetition, awkward phrasing
1: Extremely poor - ungrammatical or incomprehensible
0: No dialogue

**Output Format**: Return ONLY a JSON object: {"score": X}
Where X is a number from 0 to 10.
\end{promptbox}

\begin{promptbox}{S6: Information gain}
System:
You are a harsh judge. Punish redundancy and repetition.

User:
Dialogue:
{DIALOGUE}

**Task**: Evaluate S6 (Information Gain) on a 0-10 scale.

**Check**: Does each turn add NEW information, or does it repeat what was already said?

**GOOD (High Score)**:
- Turn 1: "Messi took a penalty"
- Turn 2: "Di Mar\u00eda celebrated with tears" (NEW: different player, emotion)
- Turn 3: "Deschamps showed frustration on bench" (NEW: coach perspective)

**BAD (Low Score)**:
- Turn 1: "Messi took a penalty"
- Turn 2: "Messi kicked the ball for the penalty" (REPETITION: same event)
- Turn 3: "Messi's penalty kick went in" (REPETITION: still same event)

**Scoring Rubric**:
10: Perfect - every turn reveals NEW information, zero redundancy
9: Excellent - minimal overlap, each turn adds substantial new content
8: Very good - mostly new info, slight repetition for context
7: Good - clear new info but some unnecessary repetition
6: Above average - new info present but noticeable redundancy
5: Average - 50% new info, 50% repetition
4: Below average - more repetition than new content
3: Poor - heavy redundancy, little new information
2: Very poor - mostly repeats previous answers
1: Extremely poor - complete redundancy
0: No dialogue

**Output Format**: Return ONLY a JSON object: {"score": X}
Where X is a number from 0 to 10.
\end{promptbox}

\subsection{Answer Evaluation and History Management}

The decomposition template applies to model responses and reference answers. The entailment template runs in both directions for factual recall and precision. History selection uses the preceding dialogue and current question.

\begin{promptbox}{Atomic-fact decomposition}
# OVERALL INSTRUCTIONS
You are an expert in understanding logical relationships. This is a Semantic Content Unit (SCU) extraction task. Given a pair of Question and Answer, your goal is to create a list of self-contained and concise claims. Each claim should be able to stand alone and be independent of other claims. Your claims should encompass all the information present in the answer.

# TASK INSTRUCTIONS
- List of Possible Causes: For scenarios involving multiple entities like red flags, vaccines, symptoms, etc., generate separate claims for each entity. This increases the number of claims.
- OR Claims: When entities are presented in an "OR" context, treat them as distinct claims.
- IF Claims: When an "if statement" is present, preserve the "if statement" context while creating the claim.
- XOR Claims: When entities have an XOR logical relationship (e.g., treatment options), create separate claims for each option.
- Try your best to list all the information. Do not miss any information.
- Instead of summarizing the original answer, break it down.

# EXAMPLE CLAIM FORMAT
- List Format: "Possible cause for [CONDITION] in [DEMOGRAPHIC] can be [ENTITY]."
- OR Format: "Possible causes include: [ENTITY X], [ENTITY Y], and [ENTITY Z]."
- OR Format: "The [CONTEXT] of treatments such as [TREATMENT X], [TREATMENT Y], and [TREATMENT Z], is not well established."
- IF Format: "[CONTEXT], please seek medical attention if [CONDITIONS]."
- XOR Format: "Either take [TREATMENT X] or [TREATMENT Y], but not both."

--

# TASK EXAMPLE
Question: I am a 33-year-old female with right lower abdominal pain, what could it be?
Answer: Possible causes for right lower abdominal pain in a young female are Appendicitis, Inflammatory bowel disease, Diverticulitis, Kidney stone, urinary tract infection, Ovarian cyst or torsion, Ectopic pregnancy, Pelvic inflammatory disease, endometriosis. Please seek medical attention if the pain is sudden and severe, does not go away, or gets worse, is accompanied by fever, nausea and vomiting, or if you have noticed blood in urine or in stool.
Claims:
[
Possible cause for right lower abdominal pain in a young female: Appendicitis,
Possible cause for right lower abdominal pain in a young female: Ovarian cyst or torsion,
Possible cause for right lower abdominal pain in a young female: Ectopic pregnancy,
Possible cause for right lower abdominal pain in a young female: Pelvic inflammatory disease,
Possible cause for right lower abdominal pain in a young female: Kidney stone,
Possible cause for right lower abdominal pain in a young female: Urinary tract infection,
Possible cause for right lower abdominal pain in a young female: Diverticulitis,
Possible cause for right lower abdominal pain in a young female: Inflammatory bowel disease,
Possible cause for right lower abdominal pain in a young female: Endometriosis,
Please seek medical attention if the pain is sudden and severe,
Please seek medical attention if the pain is accompanied by fever,
Please seek medical attention if the pain is accompanied by nausea and vomiting,
Please seek medical attention if the pain is accompanied by blood in urine,
Please seek medical attention if the pain is accompanied by blood in stool,
Possible cause for right lower abdominal pain in a young female: Emotional stress
]

# TASK EXAMPLE
Question: So what does the non reactive mean for the hep a igm
Answer: Hep A IgM refers to a specific type of antibody called Immunoglobulin M (IgM) against the virus hepatitis A. When infected with hepatitis A, these antibodies are detectable at symptom onset and remain detectable for approximately three to six months. These antibodies might also be detectable in the first month after hepatitis A vaccination. A negative or non-reactive result means no IgM antibodies against hepatitis A found in your serum, meaning the absence of an acute or recent hepatitis A virus infection.
Claims:
[
A negative or non-reactive result means that there were no IgM antibodies against hepatitis A found in your serum,
The absence of IgM antibodies against hepatitis A in your serum indicates the absence of an acute or recent hepatitis A virus infection,
Hep A IgM refers to a specific type of antibodies called Immunoglobulin M (IgM) against the virus hepatitis A,
These antibodies might also be detectable in the first month after hepatitis A vaccination,
These antibodies remain detectable for approximately three to six months after infection,
When infected with hepatitis A, these antibodies are detectable at the time of symptom onset
]

# TASK EXAMPLE
Question: What medications are contraindicated for a pregnant woman with ulcerative colitis?
Answer: methotrexate (Otrexup, Rasuvo, RediTrex) and thalidomide (Contergan, Thalomid) are both considered contraindicated for treatment of UC in pregnancy. Possible treatment for UC during pregnancy include low-risk drugs such as aminosalicylates (sulfasalazine and mesalamine), immunomodulators (azathioprine, cyclosporine A, 6-mercaptopurine) and corticosteroids. Biological agents such as Infliximab, Adalimumab, Vedolizumab and Ustekinumab are generally avoided during pregnancy as their safety in pregnancy is not well established yet.
Claims:
[
Methotrexate (Otrexup, Rasuvo, RediTrex) is contraindicated for treatment of ulcerative colitis in pregnancy,
Thalidomide (Contergan, Thalomid) is contraindicated for treatment of ulcerative colitis in pregnancy,
Aminosalicylates (sulfasalazine and mesalamine) are considered low-risk drugs for treatment of ulcerative colitis during pregnancy,
Immunomodulators (azathioprine, cyclosporine A, 6-mercaptopurine) are considered low-risk drugs for treatment of ulcerative colitis during pregnancy,
Corticosteroids are considered low-risk drugs for treatment of ulcerative colitis during pregnancy,
Treatment for ulcerative colitis during pregnancy with biological agents such as Adalimumab is generally avoided during pregnancy as their safety in pregnancy is not well established yet,
Treatment for ulcerative colitis during pregnancy with biological agents such as Vedolizumab is generally avoided during pregnancy as their safety in pregnancy is not well established yet,
Treatment for ulcerative colitis during pregnancy with biological agents such as Infliximab is generally avoided during pregnancy as their safety in pregnancy is not well established yet,
Treatment for ulcerative colitis during pregnancy with biological agents such as Ustekinumab is generally avoided during pregnancy as their safety in pregnancy is not well established yet
]

Question: What is the most safe amount of Advil to take at one time
Answer: The safe amount of Advil (ibuprofen) to take at one time depends on various factors, including your age, weight, and overall health condition. Here are general guidelines for adults:\n\n- **Standard Dosage**: The typical adult dose for pain relief is 200 mg to 400 mg every 4 to 6 hours as needed.\n- **Maximum Daily Dose**: The maximum daily dose for adults is usually 1200 mg to 3200 mg, depending on the formulation and the manufacturer's recommendations. However, it's important to stay within the lower end of this range unless specifically advised otherwise by a healthcare provider.\n\nFor example:\n- For mild to moderate pain, you might start with 200 mg every 4 to 6 hours.\n- For more severe pain, you might take 400 mg every 4 to 6 hours.\n\nIt's crucial to follow the specific instructions on the package or those provided by your healthcare provider. Overuse can lead to serious side effects, including stomach ulcers, bleeding, and kidney problems.\n\nIf you have any underlying health conditions or are taking other medications, it's best to consult with a healthcare provider to determine the safest dosage for you. Always read the label and follow the recommended dosages carefully.
Claims:
[
The safe amount of Advil (ibuprofen) to take at one time depends on various factors, including your age, weight, and overall health condition.
The safe amount of Advil (ibuprofen) to take at one time for an adult typically ranges from 200 mg to 400 mg,
Adults should take the standard dosage of Advil every 4 to 6 hours as needed for pain relief,
The maximum daily dose of Advil for adults usually ranges from 1200 mg to 3200 mg, depending on the formulation and manufacturer's recommendations,
It's important to stay within the lower end of ranges from 1200 mg to 3200 mg unless specifically advised otherwise by a healthcare provider,
For mild to moderate pain, the initial dosage of Advil for adults is 200 mg every 4 to 6 hours,
For more severe pain, the dosage of Advil for adults can be increased to 400 mg every 4 to 6 hours,
Overuse of Advil can lead to serious side effects such as stomach ulcers, bleeding, and kidney problems,
It is crucial to follow the specific instructions on the package or those provided by a healthcare provider when taking Advil,
Consulting a healthcare provider is advisable if you have underlying health conditions or are taking other medications before determining the safest dosage of Advil,
Always read the label and follow the recommended dosages carefully when taking Advil.
]

# YOUR TASK
Question: {QUESTION}
Answer: {ANSWER}
Claims:
\end{promptbox}

\begin{promptbox}{Atomic-fact entailment}
# OVERALL INSTRUCTIONS
You are an entailment judge for a triplet of (question, premise, hypothesis).

# TASK
Decide whether the premise entails the hypothesis in the context of the question.
Use only the information in the premise. If the premise is unrelated, ambiguous, or does not provide enough support, the answer is false.

# OUTPUT
Do not write chain-of-thought or step-by-step reasoning.
Return exactly one JSON object:
{"entails": true/false, "reason": "brief justification"}

# INPUT
Question: {QUESTION}
Premise: {LLM_ANSWER}
Hypothesis: {ANSWER}

JSON:
\end{promptbox}

\begin{promptbox}{Selective dialogue-history management}
You are a dialogue context manager for multi-turn video question answering.
Select only prior dialogue facts that are directly useful for answering the current question. Do not answer the current question. Do not add new facts. Do not include reasoning, analysis, formatting instructions, or <think> tags.

Dialogue history:
{DIALOGUE_HISTORY}

Current question:
{QUESTION}

Return exactly one of these formats. Use YES only when the current question has a clear reference or continuity need that prior QA resolves.
USE_CONTEXT: no
No relevant prior context.
or:
USE_CONTEXT: yes
Relevant prior dialogue context:
- one concise factual prior QA fact
- another concise factual prior QA fact
\end{promptbox}

\end{document}